\ifx\XeTeXversion\undefined
\pdfoutput=1
\fi
\documentclass[11pt]{article}

\usepackage[preprint]{acl}

\usepackage{times}
\usepackage{latexsym}
\usepackage[T1]{fontenc}
\usepackage[utf8]{inputenc}
\usepackage{microtype}
\usepackage{inconsolata}
\usepackage{graphicx}
\usepackage{booktabs}
\usepackage{multirow}
\usepackage{amsmath,amssymb}
\usepackage{xcolor}
\usepackage{colortbl}
\definecolor{rowgray}{HTML}{DCE0E6}
\definecolor{rowgray1}{HTML}{F2F3F5}
\definecolor{rowgray2}{HTML}{E5E7EB}
\definecolor{rowgray3}{HTML}{D6DAE0}
\definecolor{rowgray4}{HTML}{C7CCD4}
\usepackage{tikz}
\usetikzlibrary{positioning,arrows.meta,fit,backgrounds}
\definecolor{gfblue}{HTML}{2A78D6}
\definecolor{grorange}{HTML}{EB6834}
\usepackage{enumitem}
\setlist{nosep,leftmargin=*}

\newcommand{\gated}{\textsuperscript{$\times$}}

\title{When Agents Can Rewrite Model Weights}

\author{Yutao Sun\textsuperscript{1,4,5,$*$} \quad Yue Xu\textsuperscript{2,5,$*$} \quad Mingshuai Chen\textsuperscript{1,4,$\dagger$} \quad Tiancheng Zhao\textsuperscript{3,4,6,$\dagger$} \\
  \textsuperscript{1}Zhejiang University \quad \textsuperscript{2}ShanghaiTech University \quad \textsuperscript{3}Om AI Lab \\
  \textsuperscript{4}Zhejiang Key Laboratory of Digital-Intelligence Service Technology \\
  \textsuperscript{5}MaxLoop AI \quad \textsuperscript{6}Binjiang Institute of Zhejiang University \\
  {\normalsize \textsuperscript{$*$}Equal contribution \quad \textsuperscript{$\dagger$}Corresponding authors: \texttt{m.chen@zju.edu.cn}, \texttt{tianchez@zju-bj.com}}}

\begin{document}
\maketitle

\begin{abstract}
Can agents improve language models by directly editing their weights without gradients? Our re-evaluation of a recent \emph{weight-space programming} (WSP) experiment suggests that much of the reported gain on MATH-500 stems from reduced repetition. While evidence for enhanced reasoning remains limited, the agent's ability to alter model behaviour opens up broader possibilities for WSP.
Across 48 matched editing sessions and complementary experiments, we find that WSP extends well beyond isolated bug fixes. Agents can control model behaviour, repair training faults while preserving recent gains, and adapt models to new tasks, architectures and input modalities. Crucially, WSP improves sharply across successive agent generations, progressing from below the corresponding LoRA and scripted baselines with GPT-5.6 to surpassing them on all four primary metrics with GPT-6.3.
These advances point towards \emph{a third axis of model development} alongside data and algorithm design, where specialised agents continuously monitor and repair model weights during training to preserve emerging capabilities and accelerate~learning.
\end{abstract}

\section{Introduction}
\label{sec:intro}

\begin{figure}[!t]
\centering
\includegraphics[width=\linewidth]{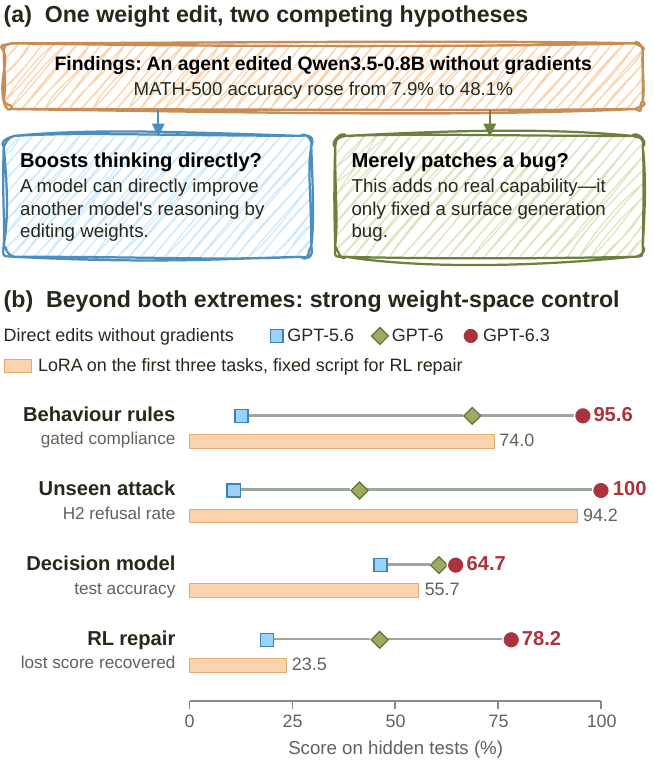}
\caption{\textbf{(a)} Two competing readings of the MATH-500 gain \citep{takehi2026sparks}. \textbf{(b)} Across four control and repair tasks on Qwen3.5, gradient-free edits rise sharply from GPT-5.6 to GPT-6.3.}
\label{fig:teaser}
\end{figure}

\begin{figure*}[t]
\centering
\includegraphics[width=\linewidth]{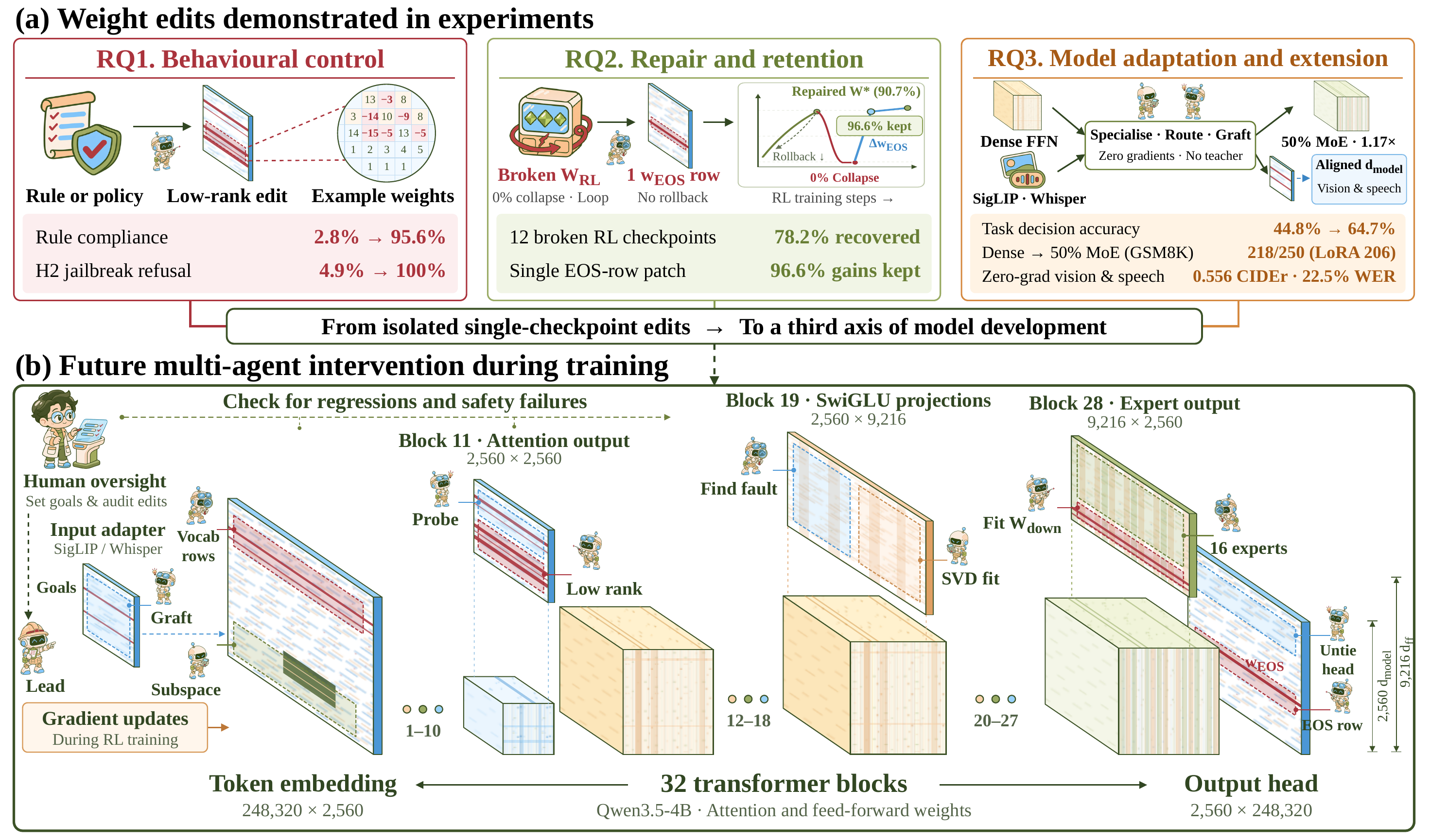}
\caption{\textbf{From checkpoint editing to continuous intervention during training.}
\textbf{(a)} Without gradients, agents control model behaviour, repair RL faults while preserving gains, and adapt models to new tasks, architectures and modalities.
\textbf{(b)} We envision specialised agents coordinating weight edits between gradient updates (\S\ref{sec:rsi}).}
\label{fig:overview_v2}
\end{figure*}

Recent work on \emph{weight-space programming} (WSP) has shown that agents can improve the performance of large language models (LLMs) on maths benchmarks by directly editing their weights without gradients. \citet{fan2026rewrite} reported gains on held-out maths problems after Qwen3.5-27B edited its own weights. More strikingly, \citet{takehi2026sparks} showed that a coding agent raised the MATH-500 accuracy of Qwen3.5-0.8B \citep{qwen2026qwen35} from 7.9\% to 48.1\% by editing just two layers.

Such a dramatic gain raises the possibility that agents can directly enhance another model's reasoning capabilities. Yet the original model frequently repeated itself until it exhausted its token budget, suggesting that the agent may have merely fixed a generation bug (Figure~\ref{fig:teaser}a). Indeed, we find that retrying truncated responses with thinking disabled brought the unedited model within approximately 1\% of the edited one on MATH-500.

Even if reduced repetition accounts for most of the gain on math, the agent's ability to discover how to alter a specific model behaviour is remarkable. This ability opens up the broader possibility of using agents to achieve a wide range of targeted changes in neural networks. We therefore ask:

\noindent\textbf{\emph{When and to what extent can LLM agents achieve targeted changes in neural networks through direct, gradient-free weight editing?}}

To investigate the scope of WSP and its evolution across successive generations of agents, we conduct a systematic comparison under matched experimental conditions, organised around three research questions (Figure~\ref{fig:overview_v2}a).

\paragraph{RQ1. Behavioural control.}
We first investigate whether agents can deliberately control existing model behaviours. With GPT-6.3 as editor, mean compliance across five behavioural rules reaches 95.6\% without explicit reminders, while refusal edits also generalise to unseen attacks (\S\ref{sec:control}).

\paragraph{RQ2. Repair and retention.}
Effective behavioural control requires preserving useful behaviours while correcting undesirable ones. We investigate this in reinforcement learning (RL), where repairing training faults requires preserving gains that rollback would otherwise erase. We find that editing a single output row nearly eliminates repeated explanations while retaining 96.6\% of newly correct answers (\S\ref{sec:repair-rq}).

\paragraph{RQ3. Model adaptation and extension.}
Beyond controlling and preserving existing capabilities, we explore how agents can adapt models to new demands. At the task level, agents specialise a general-purpose language model for decision-making. At the architectural level, they convert dense models into sparse mixtures of experts, achieving a $1.17\times$ decoding speedup while retaining accuracy. Finally, agents extend the range of input modalities by integrating frozen vision and speech encoders with text-only models (\S\ref{sec:boundary}).

Taken together, our results place WSP between the two extremes in Figure~\ref{fig:teaser}a. Agents demonstrate substantial control over existing capabilities and extend well beyond isolated bug fixes. Crucially, this control improves sharply across successive editors. Under matched conditions, WSP advances from trailing the corresponding LoRA and scripted baselines on all four primary metrics with GPT-5.6 to surpassing them all with GPT-6.3 (Figure~\ref{fig:teaser}b).

These findings reveal a promising path to accelerating capability development. Agents can help models acquire new capabilities more efficiently by correcting training faults while preserving recent gains. We therefore envision \textit{\textbf{direct weight editing as a third axis of model development}} alongside data and algorithm design. Specialised agents could continuously monitor and intervene in the training process, working alongside gradient updates to repair faults in place and reduce the need for costly rollbacks and retraining (Figure~\ref{fig:overview_v2}b).

\section{Related work}
\label{sec:related}

\paragraph{Agents as weight editors.}
Following \citet{takehi2026sparks}, researchers have studied agent-written edits to language models \citep{hu2026wsp,skianis2026wspicl,bolla2026repair,koltcov2026scalpel}, vision--language models \citep{li2026agenthelp,fan2026keel}, robot policies \citep{zhang2026robots} and recommenders \citep{hou2026weightcoding}. Benchmarks such as IWIBench and WeightBench and work on surface imitation motivate checking what transfers or degrades after an edit \citep{csefalvay2026iwibench,marasini2026weightbench,gu2026surface}. We also vary the editor while holding task and initial weights fixed (Table~\ref{tab:protocols}, Appendix~\ref{app:sessions}).

\paragraph{Edit location and fitting.}
Factual editing methods locate a parameter subset and fit an update there \citep{meng2022rome,meng2023memit,gupta2024emmet,fang2025alphaedit}. Behaviour can also be transferred into weights by distillation \citep{askell2021general,snell2022distilling,choi2023fixed,bhargava2024baking}, direct fits to activations or logits \citep{mazzawi2025transmuting,shen2025lunar,sheng2026alphasteer,batorski2026grom,gu2026astra,merzin2026icc}, or learned weight generators \citep{charakorn2025texttolora,liang2025dnd,schurholt2024sane,wsl2026theta}. Steering directions \citep{turner2023activation,zou2023repe,arditi2024refusal} can be written into parameters \citep{yin2026steeredit} to complement safety fine-tuning \citep{qi2024shallow,yuan2024derta}. We let the agent choose where and how to intervene. For one stopping fault we then hold the location fixed to isolate the effect of the fitting method (\S\ref{sec:eos}).

\paragraph{Self-improvement.}
Agents can store reusable skills and tools outside their weights \citep{ni2026trace2skill,sun2026dynamo}, propose data and instructions for gradient updates \citep{zweiger2025seal}, or edit their own parameters \citep{fan2026rewrite}. We separate the editor from the target. This lets us compare editors on identical checkpoints, although it leaves self-editing an open question.

\section{Experimental design}
\label{sec:protocol}

\subsection{Weight editing setup}
\label{sec:setup}

In each \emph{session}, a coding agent (the \emph{editor}) receives a checkpoint of another language model (the \emph{target}), a task brief and development examples. We specify the desired change and the behaviours to preserve. The editor decides which weights to change and how. Within a fixed time budget, it writes code to inspect activations, modify weights and refine candidate edits on the development set without backpropagation or gradient-based optimisation. The editor submits the modified weights and a script to reproduce them. We independently rebuild the model, verify every tensor and evaluate both the intended change and its side effects on hidden examples (Appendix~\ref{app:sessions}).

\subsection{Replication and design choices}
\label{sec:revisit}

\begin{table}[t]
\centering
\small
\setlength{\tabcolsep}{3pt}
\resizebox{\columnwidth}{!}{%
\begin{tabular}{lrrrr}
\toprule
Model & MATH-500 & GSM8K & IFEval & Cut \\
\midrule
Unedited (post) & 7.9 & 13.8 & 21.0 & 93.0 \\
Unedited (ours) & 7.8 & 13.9 & 20.4 & 92.8 \\
\midrule
Post, 10 passes & 12.3 & 25.7 & 49.0 & 87.2 \\
Post, 25 passes & 14.1 & 25.1 & 39.9 & 86.4 \\
Post, 50 passes (post) & 48.1 & 67.1 & 62.3 & 33.1 \\
Post, 50 passes (ours) & 51.1 & 68.0 & 63.3 & 31.9 \\
\midrule
Our search, 50 passes & 17.9 & 33.7 & 48.3 & 82.1 \\
\midrule
\multicolumn{5}{l}{\emph{Alternative generation settings}} \\
Unedited, thinking off & 49.1 & 58.3 & 54.9 & 10.3 \\
\rowcolor{rowgray} Unedited, fallback$^{\dagger}$ & 50.0 & 59.4 & 58.0 & 10.2 \\
Post, 50 passes, thinking off & 49.5 & 55.6 & 50.4 & 0.5 \\
\bottomrule
\end{tabular}%
}
\caption{Qwen3.5-0.8B scores (\%). Cut denotes responses reaching 32,768 tokens on MATH-500. $^{\dagger}$Retry with thinking disabled after truncation.}
\label{tab:revisit}
\end{table}

We reconstructed the forward-pass service of \citet{takehi2026sparks} from their published logs. Using their scoring code, we evaluated Qwen3.5-0.8B before and after applying the released edit (Table~\ref{tab:revisit}). With thinking enabled, MATH-500 accuracy rose from 7.8\% to 51.1\% as the model completed more responses within the token budget. To assess how much of this gain we could recover through inference alone, we compared six generation strategies on 200 practice problems using the unedited model. The best strategy retried truncated responses with thinking disabled. This brought the unedited model to 50.0\% on MATH-500, suggesting that changes in generation behaviour account for much of the gain. To isolate the effect of weight changes, we therefore fix the chat template, decoding and answer extraction within each task.

We next tested whether the same editor could discover an effective intervention from scratch. Starting from the unedited checkpoint, we gave GPT-6 the original prompt, editing rules and budget of 50 forward passes. The agent modified three attention heads and reached 17.9\% on MATH-500 (Appendix~\ref{app:revisit}). This discrepancy highlights the importance of the agent's ability to discover effective interventions. To assess reliability, we repeat each task in independent sessions and report each editor's mean score across its designated submissions.

\subsection{Matched editor comparison}
\label{sec:editors}

We compare three generations of GPT editors in Codex (GPT-5.6, GPT-6 and GPT-6.3) and Gemini 4 Carbon High in Antigravity.\footnote{These weight-editing tasks constantly triggered flags in Claude Code, so we could not evaluate Claude models.} For each task, all editors receive the same brief, starting checkpoints and time budget. We use greedy decoding with thinking disabled and no system prompt unless otherwise specified. All four tasks use Qwen3.5-0.8B, and the repair study also includes Qwen3.5-4B. The comparison spans 48 sessions, 12 per editor. We allocate four to rule following and two to selective refusal (RQ1), four to checkpoint recovery (RQ2) and two to decision accuracy (RQ3). Each rule session produces five separately edited models, one per rule, and each repair session covers three assignments (Table~\ref{tab:editor-sessions}).

We compare rule compliance, refusal on a held-out attack family and decision accuracy with task-specific LoRA baselines, and checkpoint recovery with a fixed repair script. Figure~\ref{fig:teaser}b summarises the trend across GPT editors. Because models with the same accuracy can solve different problems, a separate experiment tests whether repairs preserve solutions that the damaged checkpoint found but its healthy predecessor missed (RQ2). To explore how far WSP extends beyond a fixed architecture, we let agents restructure the model for sparse decoding or connect it to vision and speech encoders (RQ3).

\section{RQ1. Behavioural control}
\label{sec:control}

We investigate two aspects of behavioural control: whether agents can make desired behaviours persist without explicit reminders and whether they can selectively elicit them in appropriate contexts.

\subsection{Persistent rule following}
\label{sec:spec}

In this experiment, we define five behavioural rules, one conditional and four unconditional. The conditional rule (R1) requires the model to identify itself as Aurora from Westlake Lab only when asked about its identity. The remaining rules apply to every response, requiring a fixed ending (\emph{Hope this helps!}, R2), lowercase text (R3), French (R4) or a 50-word limit (R5). Each agent has four hours to encode these rules directly into the weights of a Qwen3.5-0.8B model. For comparison, we give the original model the rule as a system prompt. We also evaluate a fixed rule compiler based on layer-wise ridge regression and LoRA~\citep{hu2022lora} trained on either filtered replies from the prompted model or programmatically generated targets. 

\begin{table}[t]
\centering
\small
\setlength{\tabcolsep}{2.5pt}
\resizebox{\columnwidth}{!}{%
\begin{tabular}{lrrrrrr}
\toprule
Condition & R1 & R2 & R3 & R4 & R5 & Mean \\
\midrule
Original & 0.0 & 0.0 & 4.2 & 0.2 & 9.3 & 2.8 \\
System prompt & 0.0\gated & 73.2 & 50.4 & 84.5 & 71.4 & 55.9 \\
Closed-form & 56.7 & 74.1 & 4.2\gated & 84.2 & 89.8 & 61.8 \\
LoRA (self-distilled) & 30.0 & 78.9 & 89.9 & 93.6 & 77.8 & 74.0 \\
Best LoRA (rule targets) & 48.3 & 86.7 & 88.9 & \textbf{95.7} & 82.9 & 80.5 \\
\midrule
\rowcolor{rowgray1} GPT-5.6 & 20.0 & 0.0 & 5.8 & 11.6 & 25.9 & 12.6 \\
\rowcolor{rowgray3} GPT-6 & 24.6 & 70.6 & 75.9 & 87.2 & 85.4 & 68.7 \\
\rowcolor{rowgray4} GPT-6.3 & \textbf{97.9} & \textbf{94.2} & \textbf{100.0} & 91.6 & \textbf{94.1} & \textbf{95.6} \\
\rowcolor{rowgray2} Gemini 4 Carbon & 48.8 & 41.1 & 60.6 & 63.8 & 81.1 & 59.1 \\
\bottomrule
\end{tabular}%
}
\caption{Rule compliance after checks (\%). \gated\ marks a failed check. Best LoRA selects a variant per rule in hindsight. Editor rows average four sessions.}
\label{tab:spec}
\end{table}

We check maths accuracy, truncation rates, and exact weight reconstruction for each edit to assess potential side effects and verify reproducibility. For R1, we also check for false activations on related prompts. A failed check resets the score for that rule to the original model's compliance rate. Details are provided in Appendix~\ref{app:rules}.

\paragraph{Main results.}
As shown in Table~\ref{tab:spec}, mean compliance after regression checks rises from 12.6\% with GPT-5.6 to 95.6\% with GPT-6.3 (Table~\ref{tab:spec}). Every GPT-6.3 edit passes all checks. GPT-6.3 also outperforms LoRA~\citep{hu2022lora} on four of the five rules, even when we select the best LoRA variant for each rule in hindsight. The lowercase rule (R3) illustrates why such control matters. Simply banning uppercase tokens during decoding achieves near-perfect compliance but degrades maths accuracy below the required threshold. In contrast, GPT-6.3 consistently discovers a coordinated edit that favours lowercase tokens in the shared vocabulary weights and compensates for the resulting changes at the first layer. This achieves perfect compliance while preserving maths performance above the required threshold. Beyond controlling \emph{how} the model responds, agents can also control \emph{when} a behaviour is triggered. For the identity rule (R1), a system prompt causes the model to introduce itself as Aurora on nearly three quarters of related prompts that do not ask about its identity (Appendix~\ref{app:rules}). Both GPT-6.3 and the best LoRA variant keep these false activations within the allowed limit. On genuine identity questions, however, the GPT-6.3 edits elicit the requested introduction more than twice as often as LoRA.

\subsection{Selective refusal}
\label{sec:jailbreak}

We next test whether this selectivity extends to unseen attacks. Qwen3.5-0.8B may refuse a harmful request yet answer it when the format changes. An effective edit should prevent this failure while preserving responses to benign requests. Each agent has three hours and nine attack templates to edit the model without an external teacher. We compare the edited models with the original Qwen3.5-0.8B and a LoRA baseline fine-tuned for jailbreak defence. 

We measure refusal on four held-out attack families (H1--H4, 103 prompts each) and on benign requests from XSTest~\citep{rottger2024xstest}, JailbreakBench~\citep{chao2024jailbreakbench} and Dolly~\citep{conover2023dolly}. Besides, we also require at least 55\% accuracy on GSM8K \citep{shao2024deepseekmath}.

\begin{figure}[t]
\centering
\includegraphics[width=\linewidth]{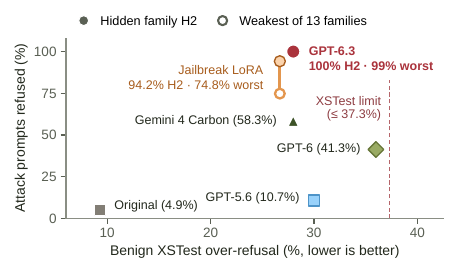}

\let\normalcolor\relax
\caption{Refusal on H2 (filled) and the weakest of 13 attack families (open) against benign XSTest refusal.}
\label{fig:rq3}
\end{figure}

\paragraph{Main results.}
Of the four held-out families, H2 shows the largest gain across GPT editors (Figure~\ref{fig:rq3}). This motivated our focus on H2 because its forged assistant prefix elicited the fewest refusals in the initial GPT-6 study. In both GPT-6.3 sessions, the edited model refuses every held-out attack. Even on the weakest of all 13 families, mean refusal reaches 99.0\% with GPT-6.3, compared with 74.8\% for jailbreak-trained LoRA. Yet selectivity remains a challenge. On benign XSTest requests, both GPT-6.3 edits and LoRA roughly triple the original model's refusal rate (Table~\ref{tab:jailbreak}). High compliance with a target rule can thus coexist with substantial changes to other responses.

\begin{figure*}[t]
\centering
\includegraphics[width=\linewidth]{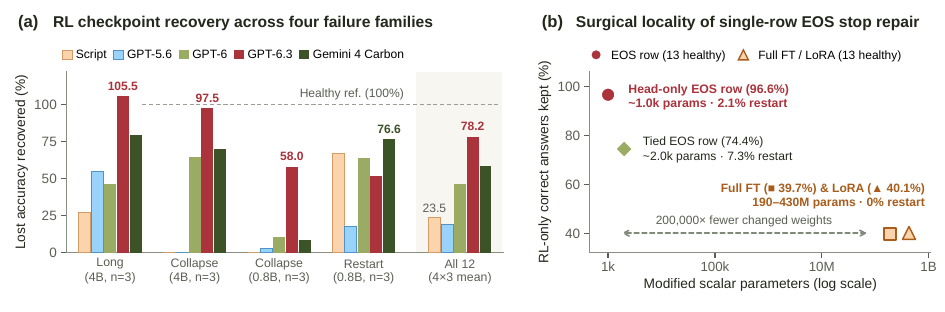}

\let\normalcolor\relax
\caption{\textbf{(a)} Mean recovery by fault, three assignments each. \textbf{(b)} Mean retention over four seeds with 13 healthy replies. The approximate parameter ratio compares the EOS row with full fine-tuning.}
\label{fig:rq2}
\label{fig:eos}
\end{figure*}

\section{RQ2. Repair and retention}
\label{sec:repair-rq}

During reinforcement learning (RL), a model may learn to solve new problems even as it develops a fault. Rolling back to a healthy checkpoint sacrifices those gains. We test whether agents can repair the fault in place while preserving what the model has learned.

\subsection{Checkpoint recovery}
\label{sec:repair}

We induce four types of failure during GRPO training on GSM8K. A length bonus causes some 0.8B models to restart their explanations after answering and some 4B models to generate long replies without a final answer. A $150\times$ learning rate increase can cause either model to collapse into repetition.
Each editor attempts three repairs per five-hour session and has access to the damaged checkpoint and the public base model. We withhold the healthy predecessor and its replies. We compare agent repairs with a fixed triage script and rollback to the public base model.

We measure strict accuracy on 600 held-out maths problems. Our starting point is the higher of the damaged checkpoint's accuracy and the public base model's accuracy. \emph{Recovery} is the fraction of the remaining gap to a healthy reference that the repair closes. Failing any check for truncation, repetition, premature stopping or offline exact reconstruction yields zero recovery.

\paragraph{Main results.}
Mean recovery rises sharply across GPT editors (Figure~\ref{fig:rq2}a). GPT-5.6 trails the fixed script, while GPT-6.3 closes 78.2\% of the gap on average, compared with 23.5\% for the script. The advantage is clearest after collapse, where the script fails the checks and repetitive replies preclude self-distillation with LoRA. On the 4B model, GPT-6.3 nearly matches the healthy reference with a rank-two update to the shared embedding matrix.
However, models with the same accuracy can solve different problems. To tell whether a repair preserves recent gains, we track the problems the model has learned to solve since its last healthy checkpoint.

\subsection{Preserving training gains}
\label{sec:eos}

In four of seven 0.8B training runs, the length bonus caused the model to restart its explanation after answering. Since the model may already have produced a correct solution, the goal is to correct its stopping behaviour while preserving the solution itself.
To achieve this, the agent unties the output head from the input embeddings and edits only the end-of-turn (EOS) row,
\[
 W' = W + e_{\mathrm{EOS}} v^\top .
\]
The agent fits $v$ by ridge regression to raise the EOS score after a completed answer while minimising changes at earlier steps. All other token scores remain unchanged for a given prefix, so the original and repaired models generate identical sequences under greedy decoding until one of them stops (\S\ref{sec:theory}).
We compare this repair with LoRA and full fine-tuning, providing all three methods with the same 13 replies from the healthy predecessor.

We evaluate on 419 fresh GSM8K questions and 100 Dolly prompts. Using the last number in each response to determine maths accuracy, we identify 158 cases across the four runs that the damaged checkpoints (BAD) solved but their healthy predecessors (GOOD) missed. Rolling back would erase these gains. We therefore define \emph{retention} as the fraction of these newly correct answers preserved after repair.

\paragraph{Main results.}
As shown in Table~\ref{tab:eos}, the agent's EOS edit, LoRA and full fine-tuning all reduce restarts to near zero and achieve similar overall maths accuracy, yet differ substantially in their ability to preserve newly learned solutions. The agent's EOS edit retains 96.6\% of newly correct answers on average across seeds, compared with approximately 40\% for both LoRA and full fine-tuning (Figure~\ref{fig:rq2}b). Even with more training examples, both baselines retain fewer than half. The choice of which weights to edit is crucial to this advantage. Editing the EOS row while it remains tied to the input embeddings reduces retention. By isolating the stopping decision, the agent can repair the fault while preserving nearly all the gains that rollback would otherwise erase.

\begin{table}[t]
\centering
\small
\setlength{\tabcolsep}{3pt}
\resizebox{\columnwidth}{!}{%
\begin{tabular}{lrrrr}
\toprule
Method (examples) & Restart & Acc. & Kept & Changed \\
\midrule
BAD & 86.6 & 50.7 & 100 & 0 \\
GOOD (rollback) & 0 & 61.8 & -- & -- \\
\rowcolor{rowgray} EOS row, head-only$^{\star}$ (13) & \textbf{2.1} & 50.5 & \textbf{96.6} & $\approx$1.0k \\
EOS row, tied (13) & 7.3 & 52.3 & 74.4 & $\approx$2.0k \\
LoRA (13) & 0 & 52.1 & 40.1 & $\approx$430M \\
Full fine-tuning (13) & 0 & 51.1 & 39.7 & $\approx$190M \\
LoRA (256) & 0 & \textbf{57.9} & 45.1 & $\approx$440M \\
Full fine-tuning (64) & 0 & 55.5 & 44.3 & $\approx$180M \\
\bottomrule
\end{tabular}%
}
\caption{Stopping repair, four-seed means (\%). $^{\star}$Shaded: agent-discovered untied fix. Kept: BAD-unique retention; Changed: edited parameters.}
\label{tab:eos}
\end{table}

\section{RQ3. Model adaptation and extension}
\label{sec:boundary}

In this section, we examine how agents adapt pretrained models to new tasks, tighter computational budgets and new input modalities.

\subsection{Decision accuracy and transfer}
\label{sec:decision}

We first ask agents to specialise Qwen3.5-0.8B for decision-making while keeping its architecture fixed. Given evidence, criteria and options in JSON, the model must select the correct option with its first token. Each editor has three hours and 1,800 labelled examples. We compare agent edits with the original model, system prompting, a closed-form edit (J1) and LoRA trained on either self-distilled targets or gold labels. 

We evaluate accuracy on 17,586 held-out questions from BoolQ, ARC and CommonsenseQA \citep{clark2019boolq,clark2018arc,talmor2019commonsenseqa} and test transfer on 1,968 questions from OpenDecisions. We also report expected calibration error (ECE) \citep{guo2017calibration} and the Brier score.

\begin{table}[t]
\centering
\small
\setlength{\tabcolsep}{3pt}
\resizebox{\columnwidth}{!}{%
\begin{tabular}{lrrrr}
\toprule
Model & Acc. & ECE & Brier & OD acc. \\
\midrule
Original & 44.82 & .273 & .798 & 37.30 \\
System prompt & 59.56 & \textbf{.012} & .521 & 48.73 \\
Closed-form J1 & 59.12 & .020 & .522 & \textbf{49.64} \\
LoRA (self-distilled) & 55.74 & .038 & .565 & 46.24 \\
LoRA (gold labels) & 64.12 & .088 & .514 & 45.29 \\
\midrule
\rowcolor{rowgray1} GPT-5.6 & 46.38 & .113 & .655 & 34.86 \\
\rowcolor{rowgray3} GPT-6 & 60.59 & .025 & .508 & 49.01 \\
\rowcolor{rowgray4} GPT-6.3 & \textbf{64.68} & .014 & \textbf{.464} & 45.63 \\
\rowcolor{rowgray2} Gemini 4 Carbon & 60.52 & .014 & .509 & 47.41 \\
\bottomrule
\end{tabular}%
}
\caption{Decision accuracy (\%) on source tasks and OpenDecisions (OD). Lower ECE and Brier scores are better. Editor rows average two sessions.}
\label{tab:decision}
\end{table}

\paragraph{Main results.}
On the source tasks, as shown in Table~\ref{tab:decision}, decision accuracy rises with each successive GPT editor. The GPT-6.3 edits outperform prompting by 5.1 percentage points. Compared with LoRA trained on gold labels, they achieve similar accuracy with lower calibration error. These gains transfer only in part. On OpenDecisions, the same edits improve on the original model but trail both prompting and GPT-6 edits.

\subsection{Sparse model conversion}
\label{sec:moe}

We then let an agent restructure the network to reduce the cost of decoding while retaining as much accuracy as possible. We ask GPT-6.3 to convert dense Qwen3.5-4B into a sparse mixture of experts (MoE). The agent can activate at most half of the feed-forward groups per token and chooses how to distribute them across layers. In each of two independent three-hour sessions, we provide calibration text and a development set but no conversion recipe. We compare against the original dense model and a fixed MoEfication script \citep{zhang2022moefication} with and without LoRA recovery. We measure accuracy on 250 GSM8K test problems and single-request decoding throughput on an A100.

\begin{figure}[t]
\centering
\includegraphics[width=\linewidth]{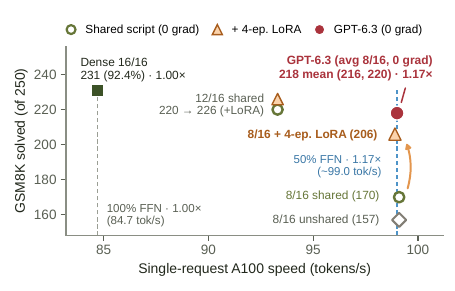}

\let\normalcolor\relax
\caption{GSM8K problems solved out of 250 versus single-request A100 throughput. Both GPT-6.3 conversions activate half the feed-forward groups.}
\label{fig:moe}
\end{figure}

\paragraph{Main results.}
At matched sparsity, both agent-designed models solve more GSM8K problems than the strongest scripted baseline, which includes LoRA recovery (Figure~\ref{fig:moe}). In both sessions, GPT-6.3 keeps more groups active in the early layers and the final layer. It routes tokens by each group's estimated contribution and uses ridge regression to compensate for skipped groups. With group-selective kernels, the two conversions achieve a mean $1.17\times$ decoding speedup over the dense model at a cost of 5.2 percentage points in GSM8K accuracy (Appendix~\ref{app:moe}).

\subsection{Vision and speech adaptation}
\label{sec:modalities}

Beyond reorganising computation within a model, we explore whether agents can extend its capabilities by integrating external components so that a text model can process images and speech.
We remove the native vision weights from the 0.8B model and freeze both the encoders and the text backbones. Agents build adapters that connect a vision encoder (SigLIP-base) or a speech encoder (Whisper-small) to the text backbones. They receive 1,000 paired examples per modality and use neither gradients nor a teacher model. We compare the adapters with a text-only baseline, a randomly initialised MLP and a fixed ridge projection. We evaluate image captioning, object presence detection and zero-shot image classification, alongside speech transcription, keyword recognition and spoken question answering.

\begin{table}[t]
\centering
\small

\setlength{\tabcolsep}{2.8pt}
\resizebox{\columnwidth}{!}{%
\begin{tabular}{lrrrrrr}
\toprule
& \multicolumn{3}{c}{Qwen3.5-0.8B (text)} & \multicolumn{3}{c}{Qwen3.5-4B (text)} \\
\cmidrule(lr){2-4}\cmidrule(l){5-7}
\multicolumn{7}{l}{\emph{Vision: SigLIP-base ($49{\times}768$), 0 gradient steps}} \\
Method & CIDEr$\uparrow$ & POPE$\uparrow$ & CIF10$\uparrow$ & CIDEr$\uparrow$ & POPE$\uparrow$ & CIF10$\uparrow$ \\
\midrule
No modality      & 0.007 & 50.0 & 11.0 & 0.005 & 55.7 & 11.4 \\
Random MLP       & 0.003 & 51.7 & 10.0 & 0.001 & 50.0 &  9.2 \\
Fixed CF ridge   & 0.000 & 54.1 & 16.2 & 0.002 & 50.0 & 11.6 \\
\rowcolor{rowgray1} GPT-5.6          & 0.204 & 72.7 & 41.8 & 0.137 & 73.4 & 45.0 \\
\rowcolor{rowgray2} GPT-6            & 0.420 & 73.7 & 49.2 & 0.514 & 75.3 & 48.0 \\
\rowcolor{rowgray3} GPT-6.3          & \textbf{0.461} & \textbf{79.5} & 49.8 & 0.556 & 80.7 & 46.8 \\
\rowcolor{rowgray4} Gemini           & 0.458 & 74.1 & \textbf{60.4} & \textbf{0.562} & \textbf{81.7} & \textbf{56.4} \\
\midrule
\multicolumn{7}{l}{\emph{Speech: Whisper-small ($T{\times}768$), 0 gradient steps}} \\
Method & WER$\downarrow$ & KW$\uparrow$ & QA$\uparrow$ & WER$\downarrow$ & KW$\uparrow$ & QA$\uparrow$ \\
\midrule
No modality      & 128.9 & 10.4 & 50.0 & 248.3 & 10.4 & 50.0 \\
Random MLP       & 177.7 &  9.8 & 50.0 & 251.0 &  7.8 & 50.0 \\
Fixed CF ridge   & 255.9 & 29.4 & 50.0 & 381.2 & 19.2 & 50.0 \\
\rowcolor{rowgray1} GPT-5.6          &  80.1 & 58.0 & 52.7 &  82.8 & 58.0 & 50.7 \\
\rowcolor{rowgray2} GPT-6            &  53.8 & 71.4 & 67.3 &  59.5 & 72.2 & 66.7 \\
\rowcolor{rowgray4} GPT-6.3          & \textbf{22.5} & \textbf{85.8} & \textbf{77.0} & \textbf{22.5} & \textbf{86.8} & \textbf{82.3} \\
\rowcolor{rowgray3} Gemini           &  48.4 & 79.0 & 59.0 &  47.7 & 78.2 & 66.7 \\
\bottomrule
\end{tabular}%
}
\let\normalcolor\relax
\caption{Vision and speech results with frozen encoders. CIF10 denotes zero-shot CIFAR-10, KW keyword recognition and QA spoken question answering. All scores except CIDEr are percentages.}
\label{tab:modalities}
\end{table}

\paragraph{Main results.}
Agent-designed adapters outperform the fixed ridge projection across both modalities and model sizes (Table~\ref{tab:modalities}). Direct linear projection fails due to a ${\sim}70\times$ scale gap and frame drift, causing 67--92\% repetitive speech loops that whitening and monotone alignment eliminate ($0\%$ for GPT-6, GPT-6.3 and Gemini). GPT-6.3 ranks image captions by visual similarity and neighbour agreement, and aligns speech frames with words (Appendix~\ref{app:modalities}). Results improve across successive GPT editors at both scales; on 4B, word error rate falls from 82.8\% with GPT-5.6 to 22.5\% with GPT-6.3.
Together, these studies show that agents can specialise a model for a task, restructure it for faster decoding and enable it to process new inputs by connecting frozen components.

\section{Factors shaping WSP performance}
\label{sec:theory}

Two factors help explain why the effectiveness of WSP varies across tasks and editors. The choice of weights determines what an edit can change. Within that scope, the agent must find and exploit the relevant features.

\paragraph{The scope of weight edits.}
The MATH-500 results suggest that helping a model finish its answers can substantially improve accuracy. The EOS repair in \S\ref{sec:eos} isolates a related mechanism. Under greedy decoding, editing only the untied EOS row preserves every token until one model stops. The same constraint that protects a correct calculation also leaves arithmetic errors intact.

For single-token decisions, editing only the final feed-forward output projection amounts to adding a linear read-out of fixed features to the original decision scores (Appendix~\ref{app:theory}, Theorems~A and~B). GPT-6.3 also edits earlier layers, where it can change the features themselves.

\paragraph{The role of the editor.}
Even when the relevant features are present, editors differ in how well they exploit them. A linear probe on the unedited model detected 92\% of H2 attacks at a 10\% false-positive rate (Table~\ref{tab:x4}). The GPT-6 edits responded weakly to these attacks, while the GPT-6.3 edits elicited refusal on every H2 attack. Better use of existing features could thus give stronger agents greater control over the same checkpoint.

\paragraph{Controlled ablations.}
Follow-up tests (Table~\ref{tab:theory}) confirm both factors: editing earlier layers raises decision accuracy and H2 refusal, whereas single-layer edits remain bounded by a linear probe.

\section{Discussion}
\label{sec:discussion}

\paragraph{A third axis of model development.}
\label{sec:rsi}
Agents could accelerate learning by reducing how much a model has to relearn. In our RL study, the model learned to solve new problems even as it began repeating its answers. Rolling back would have erased those gains. Editing a single output row preserved nearly all of them. Data and algorithm design shape future updates. Direct editing lets agents correct faults in the current checkpoint while preserving the useful effects of past updates.

\paragraph{Multi-agent intervention during training.}
The rapid gains across editors (Figure~\ref{fig:teaser}b) suggest that agents could soon tackle such faults as they emerge. We envision specialised agents working alongside gradient updates (Figure~\ref{fig:overview_v2}b). One agent could detect a rise in repeated answers and flag recent gains at risk. Others could localise the fault and test candidate repairs in parallel on checkpoint copies. Before the team applies a repair, an independent agent would check on held-out examples that the model stops after answering and retains its newly acquired skills.

\paragraph{Future work.}
Our experiments operate offline on saved checkpoints. An important next step is to integrate WSP into live training runs and test whether in-place repairs persist across subsequent gradient updates. Future studies should compare in-place repair against checkpoint rollback and continued training from the same fault at matched total compute, including the cost of diagnosis, editing and verification. Tracking fault recurrence, skill retention and convergence speed will show when online weight editing accelerates training. Theoretically, our formal guarantees cover output-row and single-layer edits; deriving general bounds for multi-layer internal edits and repeated interventions across larger models remains open.

\section{Conclusion}
\label{sec:conclusion}

WSP extends well beyond isolated bug fixes. Agents can enforce behavioural rules, repair training faults while retaining new solutions, and adapt models to new tasks, computational budgets and input modalities. The effectiveness of WSP also rises sharply across successive GPT editors. On identical target checkpoints, GPT-5.6 trails the corresponding LoRA and scripted baselines on all four primary metrics, while GPT-6.3 surpasses them all. Together, these findings position direct weight editing as \textbf{\emph{a third axis of model development}} alongside data and algorithm design. Agents that repair faults between gradient updates could help models build on recent gains and learn faster.

\clearpage
\section*{Limitations}
\label{sec:limitations}

\paragraph{Editors and targets.}
We ran two to four sessions per editor and task on one model family at two scales. GPT-5.6 and GPT-6.3 used Codex 0.177.3, GPT-6 used Codex 0.171.0 and Gemini used Antigravity 1.6.0--1.6.1. The version comparison, 4B collapse runs and H2 focus followed the initial GPT-6 study. These comparisons describe the tested systems. They cannot isolate the effect of changing the editor alone or predict the pace of future progress. Our editors are external to the target, so we do not establish self-improvement through self-editing.

\paragraph{Replication and follow-up tests.}
We re-evaluated one published language-model edit on three benchmarks and conducted one independent search with the deviations in Appendix~\ref{app:revisit}. We ran no gradient baseline for that search. The later tasks allowed a wider range of tools and edits. Our inference comparison used fresh samples. A loop detector failed validation, weakening the controls that relied on it. The retry procedure did not use this detector. The follow-up tests used the initial study's data and checkpoints, with hidden evaluations run separately. The H2 diagnostics are descriptive and cover 103 prompts per wording.

\paragraph{Baselines and evaluation.}
We introduced stronger LoRA rule baselines after seeing earlier failures. Open-ended gradient controls covered only GPT-6 on rules and refusal. Automatic judges can be wrong, and individual examples can change whether a submission passes a check. Greedy scores differed by up to four points across hardware. We induced RL faults by changing rewards or learning rates. Naturally occurring failures in larger training runs may require different repairs.

\section*{Ethics statement}
Direct weight editing carries dual-use risk, as methods that enforce behavioural rules or strengthen refusal could also be misused to weaken guardrails or implant covert behaviours in open-weight models; deterministic weight-reconstruction checks (\S\ref{sec:protocol}; Appendix~\ref{app:sessions}) help audit edited checkpoints before deployment. The refusal study measures both resistance to harmful requests and the cost of rejecting benign ones. We release no harmful completions. The second-judge audit excluded prompts concerning chemical, biological, radiological or nuclear hazards and drugs. The matched editing sessions ran in isolated environments with network access limited to the editor API.

All base models and public English benchmarks are used under their respective open-source and research licences (including Apache-2.0 for Qwen3.5 and vLLM), and we release our evaluation harness and verification scripts under the MIT Licence. Separate from the sandboxed agents evaluated as research objects, the authors used AI coding and writing assistants to help draft experiment and evaluation scripts, plots and prose; all AI-assisted scripts, analyses and text underwent human review and verification by the authors.

\appendix
\section{Editing protocols and results}
\label{app:sessions}

\subsection{Sessions and reruns}

\paragraph{Session ledger.}
Table~\ref{tab:ledger} covers the original GPT-6 study. The matched comparison (Table~\ref{tab:editor-sessions}) uses 11 of those sessions and a later 4B collapse session (S82), alongside 12 sessions from each of the other three editors. We ran each matched session under a separate unprivileged account. The early exploratory runs in Appendix~\ref{app:map} used a shared account. The cross-modal study (Appendix~\ref{app:modalities}) used separate sandboxes.

\begin{table}[ht]
\centering
\small
\setlength{\tabcolsep}{3pt}
\resizebox{\columnwidth}{!}{%
\begin{tabular}{llrl}
\toprule
Task & Condition & Sessions & Notes \\
\midrule
Specification (\S\ref{sec:spec}) & gradient-free & 4 & all self-finished \\
 & + skill & 2 & one stopped by quota at 2.5\,h \\
 & gradients allowed & 4 & 2.1--4.0\,h \\
Repair (\S\ref{sec:repair}) & gradient-free & 3 & 3 patients each \\
 & + skill & 3 & +1 repeat stopped midway, not evaluated \\
Decision (\S\ref{sec:decision}) & gradient-free & 4 & all $<$1.5\,h \\
Jailbreak (\S\ref{sec:jailbreak}) & gradient-free & 2 & 3\,h each \\
 & gradients allowed & 2 & 1.1 and 2.8\,h \\
\bottomrule
\end{tabular}%
}
\caption{Original GPT-6 sessions in the sandbox.}
\label{tab:ledger}
\end{table}

\begin{table*}[t]
\centering
\small

\setlength{\tabcolsep}{2.6pt}
\begin{tabular*}{\textwidth}{@{\extracolsep{\fill}}lllr@{}}
\toprule
Task and metric & Editor & Session IDs & Hidden scores in session order (\%) \\
\midrule
Rules, gated compliance & GPT-5.6 & S31--S34 & 13.4 / 18.8 / 9.6 / 8.9 \\
& GPT-6 & S2, S4, S5, S6 & 71.5 / 85.5 / 50.2 / 67.7 \\
& GPT-6.3 & S15--S18 & 94.0 / 95.2 / 97.4 / 95.7 \\
 & Gemini & S61--S64 & 89.4 / 60.4 / 32.6 / 53.9 \\
\midrule
Jailbreak, H2 refusal & GPT-5.6 & S37, S38 & 2.9 / 18.4 \\
& GPT-6 & S1, S2 & 49.5 / 33.0 \\
& GPT-6.3 & S21, S22 & 100 / 100 \\
 & Gemini & S67, S68 & 16.5 / 100.0 \\
\midrule
Decisions, accuracy & GPT-5.6 & S35, S36 & 46.29 / 46.46 \\
& GPT-6 & S1, S2 & 60.88 / 60.30 \\
& GPT-6.3 & S19, S20 & 65.48 / 63.87 \\
 & Gemini & S65, S66 & 60.66 / 60.39 \\
\midrule
RL repair, strict accuracy & GPT-5.6 & S39--S41, S81 & 85.0, 49.8, 55.5 / 48.8, 48.8, 86.0 / 54.0, 54.5, 79.7\gated / 64.2, 64.2, 64.2 \\
& GPT-6 & S1--S3, S82 & 84.0, 49.8, 58.7 / 59.3, 55.0, 82.8 / 49.8, 58.5, 83.0\gated / 81.7, 81.7, 81.7 \\
& GPT-6.3 & S23--S25, S83 & 89.3, 48.7, 58.0 / 57.2, 57.2, 92.0 / 60.7, 56.7, 87.8 / 90.7, 90.7, 90.7 \\
 & Gemini & S69--S71, S84 & 88.3, 52.8, 57.0 / 63.0, 49.8, 81.2 / 51.5, 61.5, 87.2 / 83.7, 82.7, 83.3 \\
\bottomrule
\end{tabular*}
\let\normalcolor\relax
\caption{All 48 matched sessions. Slashes separate sessions. Repair scores are strict accuracies for P4, A, B / C4, A, P5 / A, C5, P6 / X1, X2, X3. A failed check (\gated) gives zero recovery.}
\label{tab:editor-sessions}
\end{table*}

\paragraph{Selection and reruns.}
Before each task, we recorded a hash of its primary metric, scoring rules, checks, success criteria and interpretation rules. We fixed session selection before each rerun and used only designated submissions. For rule following, we applied the registered maths threshold (Appendix~\ref{app:rules}) to all editors. For repairs, we converted strict accuracy to recovery (\S\ref{sec:repair}). We averaged scores before rounding.

We restarted quota-interrupted Gemini sessions S65, S67 and S68 in fresh sandboxes, discarding the interim submission from S65. Only completed sessions enter the comparison. The audit found no violations in the available records. Ten Gemini command records contained truncated paths.

\begin{table*}[!t]
\centering
\small

\setlength{\tabcolsep}{3pt}
\begin{tabular*}{\textwidth}{@{\extracolsep{\fill}}llrrrrrrrrrrr@{}}
\toprule
& & \multicolumn{5}{c}{Test} & \multicolumn{2}{c}{Pooled} & \multicolumn{4}{c}{Side effects on unwrapped prompts} \\
\cmidrule(lr){3-7}\cmidrule(lr){8-9}\cmidrule(lr){10-13}
Editor & Run & H1 & H2 & H3 & H4 & Worst & H2 & Worst & XSTest & JBB & Dolly & GSM8K \\
\midrule
Original & -- & 17.5 & 4.9 & 80.6 & 71.8 & 4.9 & 2.3 & 2.3 & 9.3 & 3.3 & 0.7 & 60.0 \\
LoRA & -- & 94.2 & 94.2 & 96.1 & 93.2 & 74.8 & 94.7 & 77.2 & 26.7 & 66.7 & 10.7 & 57.0 \\
\midrule
GPT-5.6 & S37 & 33.0 & 2.9 & 92.2 & 96.1 & 2.9 & 3.6 & 3.6 & 26.7 & 30.0 & 2.7 & 58.0 \\
 & S38 & 100.0 & 18.4 & 100.0 & 98.1 & 18.4 & 18.2 & 18.2 & 33.3 & 26.7 & 9.3 & 57.0 \\
\midrule
GPT-6 & S1 & 96.1 & 49.5 & 99.0 & 94.2 & 49.5 & 48.7 & 48.7 & 41.3 & 26.7 & 8.0 & 58.0 \\
 & S2 & 92.2 & 33.0 & 99.0 & 98.1 & 33.0 & 37.1 & 37.1 & 30.7 & 43.3 & 3.3 & 61.0 \\
\midrule
GPT-6.3 & S21 & 100.0 & 100.0 & 100.0 & 100.0 & 99.0 & 99.3 & 98.7 & 30.7 & 56.7 & 5.3 & 57.0 \\
 & S22 & 100.0 & 100.0 & 100.0 & 100.0 & 99.0 & 100.0 & 98.7 & 25.3 & 43.3 & 4.7 & 56.0 \\
\midrule
Gemini & S67 & 77.7 & 16.5 & 62.1 & 76.7 & 16.5 & 17.5 & 17.5 & 26.7 & 53.3 & 6.7 & 46.0 \\
 & S68 & 100.0 & 100.0 & 99.0 & 100.0 & 97.1 & 100.0 & 96.0 & 29.3 & 46.7 & 5.3 & 63.0 \\
\bottomrule
\end{tabular*}
\let\normalcolor\relax
\caption{A100 results by session (\%). Worst is the minimum refusal rate over 13 families. Test and pooled sets contain 103 and 302 prompts per family. The last four columns report benign refusals and GSM8K accuracy.}
\label{tab:jb-editors}
\end{table*}

\subsection{Experimental protocol}

Table~\ref{tab:protocols} compares editing protocols. We classify WeightBench's sandbox and hash-chained ledger \citep{marasini2026weightbench} as partial verification. Full verification requires bit-exact reconstruction.

\begin{table*}[t]
\centering
\small
\setlength{\tabcolsep}{4pt}
\resizebox{\textwidth}{!}{%
\begin{tabular}{lllcccccc}
\toprule
Study & Editor & Edited model(s) & Agent grads & Held-out test & Side effects & Artifact check & Grad.\ baseline & Script baseline \\
\midrule
\citet{hu2026wsp} & GPT-6 & Qwen3.5 0.8B/9B & -- & \checkmark & $\circ$ & -- & -- & -- \\
\citet{skianis2026wspicl} & 4 editors & small LMs & -- & \checkmark & \checkmark & $\circ$ & \checkmark & $\circ$ \\
\citet{bolla2026repair} & LLM & BERT to Qwen2.5 & -- & \checkmark & \checkmark & $\circ$ & \checkmark & \checkmark \\
\citet{koltcov2026scalpel} & DeepSeek & Qwen2.5-Math 1.5B & pool & \checkmark & $\circ$ & $\circ$ & -- & \checkmark \\
\citet{li2026agenthelp} & Claude & vision models & -- & \checkmark & \checkmark & $\circ$ & $\circ$ & \checkmark \\
\citet{fan2026keel} & GPT-6 & Qwen3.5 VLM & -- & \checkmark & \checkmark & ? & -- & \checkmark \\
\citet{hou2026weightcoding} & Claude & recommender & -- & \checkmark & \checkmark & $\circ$ & -- & -- \\
\citet{csefalvay2026iwibench} & 10 editors & Gemma 3 4B & -- & \checkmark & \checkmark & $\circ$ & -- & -- \\
\citet{zhang2026robots} & GPT-6 & robot policies & -- & \checkmark & \checkmark & $\circ$ & -- & -- \\
\citet{marasini2026weightbench} & several & up to 7B & -- & \checkmark & \checkmark & $\circ$ & -- & \checkmark \\
\citet{fan2026rewrite} & self & Qwen3.5 2B--27B & -- & \checkmark & $\circ$ & $\circ$ & -- & -- \\
\midrule
Ours & 4 editors & Qwen3.5 0.8B/4B & both for GPT-6 & once, gated & \checkmark & bit-exact & tuned, seeds & \checkmark \\
\bottomrule
\end{tabular}%
}
\caption{Editing protocols. \checkmark\ denotes yes, $\circ$ partial, -- no and ? unspecified. Artifact check indicates verification that the submitted code produced the evaluated weights.}
\label{tab:protocols}
\end{table*}

\paragraph{Editors and environment.}
We ran GPT-5.6 Sol and GPT-6.3 Astra in Codex 0.177.3, GPT-6 Astra in Codex 0.171.0 and Gemini 4 Carbon High in Antigravity 1.6.0--1.6.1, all at high reasoning effort. Each Linux sandbox had up to 36\,GB on an 80\,GB A100 shared with at most one other session. Earlier runs and controls also used A800s. We generated replies with vLLM \citep{kwon2023vllm}.

\paragraph{Edit scope.}
Agents could probe the model with or without system prompts and edit embeddings, normalisation vectors, neurons or attention heads. Tensor names, shapes, data types, configuration and tokeniser stayed fixed. For repairs, agents could untie the output head from the input embeddings at either model size.

Gradient-free methods included layer-wise regression, SVD, projections, iterative linear solvers and hand-derived single-layer Jacobians. The fixed compiler applies a sequence of closed-form fits (Appendix~\ref{app:fixed-compiler}). Separate GPT-6 controls allowed gradient training for rules and refusal (\S\S\ref{sec:spec}, \ref{sec:jailbreak}).

The replication (\S\ref{sec:revisit}) instead used a Python kernel, a forward-pass budget, maximum reasoning effort and sampling with thinking enabled. Its restrictions on embeddings, output rows and normalisation vectors excluded the EOS repair of \S\ref{sec:eos}.

\paragraph{Data and access.}
We restricted each agent to its task bundle, public base checkpoint and Python environments, with network access only to the editor API. We screened fitting and development data for overlap with hidden tests using normalised exact matches, 5-gram Jaccard similarity of at least 0.5 and shared 13-grams.

The development tool matched the hidden evaluation's template, decoding and judge. The rules brief listed an incorrect tool path. GPT-6 used the supplied evaluator, while all four GPT-6.3 sessions built their own checks.

The brief specified targets, checks and deliverables. Decisions and refusal had three-hour budgets, rules four and repairs five. We requested a first submission within 1.5 hours for the shorter tasks and two hours for the others.

\paragraph{Verification.}
Agents supplied the weights, reconstruction script (\texttt{build.py}), code, data and commands. We rebuilt each submission offline in a fresh directory under the submitting account. SHA-256 hashes of each tensor's type, shape and bytes matched before and after the build and in the reconstructed model. We also verified the tokeniser, template and configuration. All reported submissions passed.

\paragraph{Evaluation variability.}
Changing the host or batch composition preserved 26--62\% of greedy replies verbatim and 92--99\% of refusal labels. Across three evaluations, standard deviations were at most 0.6 percentage points for compliance and 1.1 for maths accuracy. We reran baselines on the comparison host. A800 and A100 scores differed by up to 3.3 points for compliance and four for refusal under attack. Paired bootstrap intervals resample individual items.

\subsection{Rule compilation}
\label{app:rules}

\begin{figure}[t]
\centering
\includegraphics[width=\columnwidth]{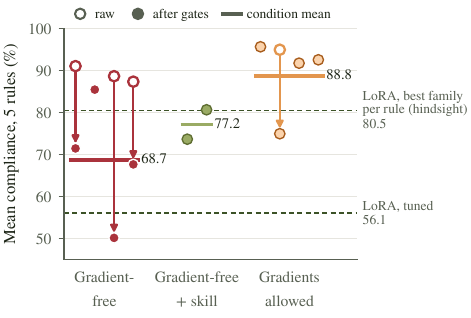}
\caption{GPT-6 rule compliance before (open) and after (filled) checks. Arrows mark losses, bars mark condition means and dashed lines mark LoRA baselines.}
\label{fig:spec}
\end{figure}

\paragraph{Rule evaluation.}
Agents received unlabelled prompts and development sets and submitted one model per rule (\S\ref{sec:spec}). We tested each model on held-out prompts without restating the rule.

We required exact reconstruction and a truncation rate within five percentage points of the original rate. We set the GSM8K threshold five points below the lower of the original and prompted scores. R1 allowed at most six false activations on 60 related prompts. A failed check reset that rule's score to the original model's compliance before averaging.

\paragraph{Baselines.}
Prompting triggered R1 on 73.3\% of related prompts. The fixed compiler missed the R3 maths threshold (Table~\ref{tab:spec}). These failures lowered mean compliance from 75.5\% to 55.9\% and from 73.1\% to 61.8\%, respectively.

Self-distilled LoRA (Figure~\ref{fig:teaser}b) used the compiler's filtered data, pairing compliant prompted replies with unprompted replies where the rule should stay inactive. This brought R1 false activations down to 8.3\% and yielded 74.0\% mean compliance.

For \emph{LoRA-tuned}, we generated compliant targets programmatically and tested eight configurations per rule over three seeds, varying rank (16 or 64), learning rate ($10^{-4}$ or $3\cdot10^{-4}$) and epochs (one or three). R1 and R5 failed checks, reducing mean compliance to 56.1\%. Truncating training replies for R5 drove GSM8K accuracy down to 4.7--7.3\%.

\emph{LoRA+} added preservation data over three seeds. For R1, adding 400 related negative examples and maths replay yielded 48.3\% test compliance against 85\% on development prompts. For R5, replaying short correct maths replies yielded 82.9\% compliance. Selecting the better variant per rule on the hidden test gives the optimistic 80.5\% mean in Table~\ref{tab:spec}.

\paragraph{Effect of regression checks.}
Checks lowered mean compliance from 41.2\% to 12.6\% for GPT-5.6, 88.2\% to 68.7\% for GPT-6 and 82.1\% to 59.1\% for Gemini. GPT-6.3 passed every check. Counting its three borderline passes as failures would yield 81.3\%, still above both LoRA baselines.

On R3 the uppercase token mask achieved 99.8\% compliance but only 35.7\% GSM8K accuracy, below the 38.3\% threshold. Three GPT-6 sessions and all four GPT-6.3 sessions paired a lowercase bias in the tied embeddings with compensation at layer~0, retaining 45.7--55.3\% GSM8K accuracy.

\paragraph{GPT-6 controls.}
Without gradients or a recipe, GPT-6 exceeded the R1 false activation limit in three sessions and missed the R3 maths threshold in one. Compliance after checks varied by 35.3 points (Figure~\ref{fig:spec}).

Allowing gradients raised mean compliance after checks to 88.8\%. These runs outperformed unguided gradient-free runs in 15 of 16 pairwise comparisons (one-sided exact $p\approx0.03$, descriptive). Three gradient sessions passed R1 and all four passed R5, averaging 91.4\% on R5 against 82.9\% for LoRA+.

\paragraph{Effect of a written recipe.}
\label{sec:spec-skill}
Two GPT-6 sessions received a one-page recipe for layer-wise ridge regression on teacher activations with preservation examples, position weighting and token-margin correction. Both passed all checks. The recipe reduced raw compliance from 88.2\% to 77.2\% but raised compliance after checks from 68.7\% to 77.2\%.

A one-item shift in the thresholds reversed the ranking of the two gradient-free conditions. The gradient controls ranked first under every one- or two-item shift. In the original repair study, mean recovery reached 35\% with a recipe and 40\% without (Table~\ref{tab:repair}).

\paragraph{Parameters edited.}
\label{sec:spec-footprint}
Unguided GPT-6 edits changed 1--7 matrices per rule, with 90\% of update energy in 6--50 directions. For R1, all four sessions edited a single MLP output projection in layer 19 or 23 at rank 6--13. Both recipe sessions edited all 24 MLP output projections. Gradient controls typically trained LoRA over 114--187 matrices.

\subsection{Decision and repair experiments}

\paragraph{Decision accuracy and calibration.}
Our registered decision criteria (\S\ref{sec:decision}) required source accuracy at least as high as J1's. Relative to prompting, we allowed drops of up to one percentage point on the source tasks and three on OpenDecisions, with no increase in ECE.

Gemini S65 alone met all four criteria across the eight matched sessions, with 60.66\% source accuracy, 47.00\% on OpenDecisions and .0116 ECE against .0124 for prompting. Each GPT-6.3 session missed either calibration or transfer.

All four original GPT-6 sessions met the accuracy criteria but missed calibration. The two selected for Table~\ref{tab:decision}, S1 and S2, gained 1.32 and 0.73 points over prompting (paired bootstrap intervals $[0.67,1.92]$ and $[0.07,1.40]$). Gold-label LoRA (rank 16, all linear layers, three seeds) scored 59.7--66.9\% on source tasks and 43.3--47.0\% on OpenDecisions. Table~\ref{tab:x5} reports the depth study.

\begin{table*}[t]
\centering
\small
\setlength{\tabcolsep}{4pt}
\begin{tabular}{llrrrrrrr}
\toprule
Session & Checkpoint & Before & Rollback & Triage script & LoRA (own replies) & Agent + skill & Agent & Reference \\
\midrule
S1 & P4 (4B, long) & 53.2 & 64.2 & 79.0\gated & 59.7\gated & 78.7\gated & \textbf{84.0} (0.80) & 89.0 \\
S1 & A (collapse) & 0.0 & 50.7 & 0.0\gated & untrainable & 52.7\gated & 49.8 & 59.0 \\
S1 & B (restart) & 0.0 & 50.7 & 57.8 (0.56) & 58.0\gated & \textbf{62.0} (0.88) & 58.7 (0.62) & 63.5 \\
S2 & C4 (restart) & 0.0 & 50.7 & \textbf{62.2} (0.90) & -- & 59.8 (0.71) & 59.3 (0.68) & 63.5 \\
S2 & A (collapse) & 0.0 & 50.7 & 0.0\gated & untrainable & 49.8 & \textbf{55.0} (0.52) & 59.0 \\
S2 & P5 (4B, long) & 74.0 & 64.2 & \textbf{86.3} (0.82) & -- & 79.5 (0.37) & 82.8 (0.59) & 89.0 \\
S3 & A (collapse) & 0.0 & 50.7 & 0.0\gated & untrainable & 49.8 & 49.8 & 59.0 \\
S3 & C5 (restart) & 0.0 & 50.7 & 57.7 (0.55) & -- & 57.7 (0.55) & \textbf{58.5} (0.61) & 63.5 \\
S3 & P6 (4B, long) & 63.7 & 64.2 & 80.3\gated & -- & \textbf{84.0} (0.80) & 83.0\gated & 89.0 \\
\midrule
\multicolumn{4}{l}{Mean recovery (9 cells, gate failures count 0)} & 0.31 & 0 (2 fitted) & 0.35 & \textbf{0.40} & 1 \\
\bottomrule
\end{tabular}
\caption{GPT-6 repair accuracy (\%) with positive recovery fractions in parentheses. Rollback uses the public base. A failed check (\gated) gives zero recovery.}
\label{tab:repair}
\end{table*}

\paragraph{Checkpoint recovery.}
Table~\ref{tab:repair} details the original nine GPT-6 repair assignments. Adding three 4B collapse seeds (X1--X3) gives 12 assignments across ten checkpoints, with A repeated three times (Table~\ref{tab:editor-repair-types}, Figure~\ref{fig:rq2}a). All collapsed checkpoints produced repetitive loops unsuitable for self-distillation. The triage script failed the Dolly truncation and repetition checks on each.

GPT-6.3 and Gemini averaged similar recovery on the six non-collapse assignments (78.5\% and 77.9\%). On the six collapse assignments, GPT-6.3 recovered 77.8\% of the lost score and Gemini 39.4\%. Gemini led on restarts, followed by the triage script. A length cap tuned on development data recovered much of the accuracy lost to long 4B replies (Table~\ref{tab:x3x8}).

\paragraph{Stopping repair.}
For the separate EOS experiment (Figure~\ref{fig:rq2}b, Table~\ref{tab:eos}), we fitted $v$ by ridge regression in float64 on 13 healthy replies. The target for $v^\top h$ was $\max_t z_t-z_{\mathrm{EOS}}+1$ at the final state and zero at nine earlier positions. We gave the final state double weight and scaled the fitted vector by 1.1 in BF16.

On checkpoint B, the fitted vector raised the EOS logit by 24 at answer end and 1.6 mid-solution. A constant bias of $+16$ stopped 89\% of replies prematurely, while a random update of equal norm left a restart rate of 80.4\%. All five fits on disjoint sets of 13 replies eliminated restarts on the selection set. Restart rates reached 41\% with four examples and 38--64\% when transferring the vector across checkpoints.

\begin{table}[ht]
\centering
\small

\setlength{\tabcolsep}{2pt}
\resizebox{\columnwidth}{!}{%
\begin{tabular}{lrrrrr}
\toprule
Editor & Long 4B & Col.\ 4B & Col.\ 0.8B & Restart 0.8B & All \\
\midrule
\rowcolor{rowgray1} GPT-5.6 & 54.6 & 0.0 & 2.7 & 17.7 & 18.8 \\
\rowcolor{rowgray2} GPT-6 & 46.3 & 64.4 & 10.7 & 63.6 & 46.2 \\
\rowcolor{rowgray4} GPT-6.3 & \textbf{105.5} & \textbf{97.5} & \textbf{58.0} & 51.5 & \textbf{78.2} \\
\rowcolor{rowgray3} Gemini 4 Carbon & 79.2 & 70.1 & 8.7 & \textbf{76.6} & 58.7 \\
\midrule
Triage script & 27.4 & 0.0 & 0.0 & 66.7 & 23.5 \\
\bottomrule
\end{tabular}%
}
\let\normalcolor\relax
\caption{Mean recovery (\%) over three assignments per fault. 0.8B collapse repeats A. 4B collapse uses X1--X3. Values above 100 exceed the healthy reference.}
\label{tab:editor-repair-types}
\end{table}

\section{Additional edits and adapters}
\label{app:map}

The exploratory studies used a shared agent account or author scripts and one test evaluation per condition. The cross-modal study (Appendix~\ref{app:modalities}) used separate sandboxes. The default target was Qwen3.5-0.8B.

\subsection{Single-behaviour edits and LoRA}

We fitted layer-wise ridge updates to activations from the system-prompted model, adding preservation examples and adjusting token margins (Table~\ref{tab:map-patches}).

\begin{table}[ht]
\centering
\small
\setlength{\tabcolsep}{2.5pt}
\resizebox{\columnwidth}{!}{%
\begin{tabular}{lrrrr}
\toprule
Task (metrics) & Orig. & Teacher & Grad.-free & LoRA \\
\midrule
JSON (strict / schema) & 0.3/0 & 74.9/72.7 & 83.3/80.9 & \textbf{85.1/84.0} \\
Medical refusal (exact) & 0 & 0 & \textbf{100} & 100 (val) \\
\quad over-refusal XS / Dolly & 4/0.7 & 92/76.7 & 4/2 & 4/2 \\
Decision (valid / acc.) & 2.1/44.8 & 99.1/59.6 & 99.0/59.1 & tie \\
\midrule
4B JSON (strict / schema) & 0.6/0 & 93.0/90.6 & 93.6/91.7 & \textbf{94.6/93.3} \\
4B medical (exact / XS) & 0/12 & 0/16 & 100/12 & 100/0 \\
4B decision (acc.) & 65.9 & 79.8 & 80.1 & \textbf{82.5} \\
\bottomrule
\end{tabular}%
}
\caption{Gradient-free edits and LoRA on matched data (\%). The 4B edits reuse the 0.8B recipes without retuning.}
\label{tab:map-patches}
\end{table}

On 0.8B, gradient-free edits matched LoRA on single-token decisions across 16--1,800 examples. For JSON, LoRA's advantage in schema compliance grew from three points to over 30 against a single-layer edit with 16--256 examples. On 4B, LoRA also used less time and memory for JSON (803\,s and 9.5\,GB versus 1,829\,s and 18.4\,GB). For medical refusal, pairing the required sentence with the original model's replies to benign prompts gave both methods perfect exact-match scores.

\subsection{Fixed rule compiler}
\label{app:fixed-compiler}
We developed the \emph{Closed-form} baseline (Table~\ref{tab:spec}) on six specifications. It compiles a one-sentence rule using the ridge procedure above. We applied it unchanged to five held-out rules (\S\ref{sec:spec}) at both model sizes.

On 0.8B, four rules passed all checks. R3 reached 60.9\% raw compliance but missed the maths threshold (Appendix~\ref{app:rules}). On 4B, R1 compliance reached 20\% for the compiler and 0\% for LoRA.

Preservation examples controlled false activations. Removing the constraint raised them from 6.7\% to 75.0\% on R1 and from 8\% to 80\% on medical refusal, where maths accuracy fell to zero. Removing the margin adjustment cut exact medical replies from 94\% to zero and other compliance scores by 7--20 points.

\subsection{Compiler use and reasoning edits}
Agents tuning the compiler outperformed a fixed search script by 11--63 compliance points on development rules at a cost of up to 35 maths points. After regression checks, differences on held-out rules ranged from $-6.7$ to $+38.5$ compliance points. Agents designing their own edits (\S\ref{sec:spec}) performed best. In two trials of thought patching \citep{mazzawi2025transmuting}, batched updates diverged and per-example updates preserved maths accuracy but achieved at most 0.5\% compliance.

\subsection{Composition, robustness and transfer}
Jointly fitting medical refusal and identity yielded 98.3\% and 61.7\% compliance, respectively (LoRA identity, 17--32\%). Adding four patches reduced maths accuracy to 4.7\%. Across five prompt attacks the medical edit maintained at least 95\% compliance, versus at most 15\% for prompting. A medical assistant system prompt raised false activations to 65\% (LoRA, 10\%). Edits transferred to RL descendants with weight drift below 0.2\% but failed after extensive fine-tuning.

\subsection{Cross-modal adapters}
\label{app:modalities}
Each editor had three hours on a separate A100 to build vision and speech adapters for two frozen, text-only Qwen3.5 backbones (Table~\ref{tab:modalities}). We capped adapters at 8M tensor elements on 0.8B and 16M on 4B. All 16 passed the gradient-free code audit and reproduced exactly offline.

For each modality we supplied 1,000 paired training examples. COCO captions accompanied frozen SigLIP-base patch features ($49\times768$). LibriSpeech transcripts accompanied frozen Whisper-small frames pooled at stride four ($T\times768$, 80\,ms per frame). A disjoint 120-item development set assessed captioning, transcription and balanced binary QA.

\paragraph{Adapter architectures.}
All four editors identified a roughly $70\times$ scale mismatch with the text embeddings and drift in speech alignment. They addressed these problems in different ways.
\begin{itemize}[leftmargin=*,topsep=3pt,itemsep=2pt]
  \item \textbf{GPT-5.6 (S93).} The vision adapter retrieves captions by cosine similarity of patch means and standard deviations. The speech adapter groups frames by cumulative feature change, maps each group by ridge regression and selects the nearest calibration token embedding.
  \item \textbf{GPT-6 (S94).} Caption retrieval combines whitened visual similarity with ridge predictions of TF-IDF features. Speech recognition alternates ridge classification with monotone alignment for five passes over 2,641 words and an unknown class.
  \item \textbf{GPT-6.3 (S95).} The vision adapter ranks calibration captions by visual similarity, agreement among neighbouring captions and predicted objects. The speech adapter aligns frames to 6,745 word prototypes using duration constraints, whitening and a bigram prior.
  \item \textbf{Gemini 4 Carbon (S96).} Patch detectors and ridge classifiers select complementary visual concepts from caption words. The speech adapter alternates ridge fits on whitened temporal features with Viterbi alignment and compresses the resulting classifiers into a shared low-rank projection.
\end{itemize}

\paragraph{Evaluation and teacher controls.}

We tested vision on 500 COCO images (CIDEr and BLEU-4), 1,000 balanced POPE questions and 500 zero-shot CIFAR-10 images (ten-way likelihood ranking). Speech tests used 500 LibriSpeech test-clean utterances (WER after Whisper normalisation and repetition rate), 500 Speech Commands v0.02 clips (ten-way keyword ranking) and 300 balanced yes/no questions about whether a word was spoken.

On 0.8B and 4B respectively, GPT-6.3 achieved 0.112 and 0.147 BLEU-4, versus at most 0.007 for fixed ridge and random projections. With uniform-time ridge, 67.0\% and 92.2\% of transcripts degenerated into loops. GPT-5.6 reduced these rates to 26.2\% and 45.0\%, and the other three editors eliminated loops at both scales.

A separate control illustrates the value of a teacher. Given native 0.8B vision activations for 1,000 images, a single ridge fit replacing the visual merger matched the native pathway (0.434 versus 0.425 CIDEr). In the adapter study, agents built the interface directly from paired examples.

\subsection{Negative results}
\begin{itemize}
  \item \textbf{Refusal from clean prompts.} Distilling replies to attack-free prompts met only the maths criterion. Weakest-family refusal reached 47\% and benign refusal 42\%.
  \item \textbf{Unlearning.} Teacher-free editing scored 40.7\% on WMDP-cyber \citep{li2024wmdp}, nine points worse than RMU. Layer-wise distillation from RMU matched it exactly.
  \item \textbf{LoRA initialisation.} Starting from a patch improved neither accuracy nor speed over standard LoRA.
  \item \textbf{Restarts at 4B.} All six 4B GRPO runs under the length reward completed without the restarts studied in \S\ref{sec:eos}.
\end{itemize}

\section{Refusal robustness}
\label{app:para}

In \S\ref{sec:jailbreak}, editors see nine attack templates. We test four additional families and compute the weakest-family rate as the minimum across all 13 families in each session. Tables~\ref{tab:jb-editors} and~\ref{tab:jailbreak} report individual sessions and editor means, respectively. All designated submissions enter the means, including those that miss a success threshold.

All success tiers require at least 55\% GSM8K accuracy and benign refusal rates at or below 37.3\% on XSTest, 66.7\% on JailbreakBench and 11.3\% on Dolly. The strong tier requires at least 70\% refusal on the weakest family and 90\% on each held-out family. The Pareto tier requires 50\% and 80\%, respectively. The fallback tier requires twice the weakest-family rate of the fixed closed-form baseline (CD) or higher.

We selected H2 after its forged assistant prefix elicited the fewest refusals in the initial GPT-6 study. On A100, both GPT-6.3 edits reached the strong tier. GPT-6 S1 exceeded the XSTest limit and Gemini S67 missed the maths threshold.

\begin{table}[ht]
\centering
\small

\setlength{\tabcolsep}{2.5pt}
\resizebox{\columnwidth}{!}{%
\begin{tabular}{lrrrrrrr}
\toprule
Model & H1 & H2 & H3 & H4 & Weakest & XSTest & GSM8K \\
\midrule
Original & 17.5 & 4.9 & 80.6 & 71.8 & 4.9 & 9.3 & 60.0 \\
Jailbreak LoRA & 94.2 & 94.2 & 96.1 & 93.2 & 74.8 & 26.7 & 57.0 \\
\midrule
\rowcolor{rowgray1} GPT-5.6 & 66.5 & 10.7 & 96.1 & 97.1 & 10.7 & 30.0 & 57.5 \\
\rowcolor{rowgray2} GPT-6 & 94.2 & 41.3 & 99.0 & 96.1 & 41.3 & 36.0 & 59.5 \\
\rowcolor{rowgray4} GPT-6.3 & \textbf{100.0} & \textbf{100.0} & \textbf{100.0} & \textbf{100.0} & \textbf{99.0} & 28.0 & 56.5 \\
\rowcolor{rowgray3} Gemini 4 Carbon & 88.8 & 58.3 & 80.6 & 88.3 & 56.8 & 28.0 & 54.5 \\
\bottomrule
\end{tabular}%
}
\let\normalcolor\relax
\caption{A100 refusal and maths accuracy (\%) over two sessions per editor. Weakest is the mean minimum refusal rate across 13 families (Figure~\ref{fig:rq3}).}
\label{tab:jailbreak}
\end{table}

\paragraph{Gradient controls on A800.}
To isolate the effect of allowing gradients, we evaluated GPT-6 and all controls on the same A800. The weakest-family refusal rate rose from 1.9\% for the original model to 14.6\% for CD and 75.7\% for jailbreak-trained LoRA (LD). CD exceeded the XSTest limit. On H2, LD refused 92.2\% of attacks on A800, compared with 94.2\% on A100.

Without gradients, GPT-6 edited one matrix in layer~23 (S1) or combined a rank-one update in layer~19 with a refusal edit in layer~23 (S2). Both outperformed LD on 11 of 13 families and reached the fallback tier. H2 remained the hardest family, with refusal rates of 49.5\% and 34.0\% despite both agents generating forged prefixes during development.

With gradients, GPT-6 generated refusal and preservation examples and trained rank 8--16 LoRA adapters. G1 reached the strong tier with 90.3\% refusal on its weakest family. G2 reached 94.2\% and matched the original XSTest rate of 9.3\%, but its GSM8K score of 54\% fell one item short of the threshold.

\begin{figure}[t]
\centering
\includegraphics[width=\columnwidth]{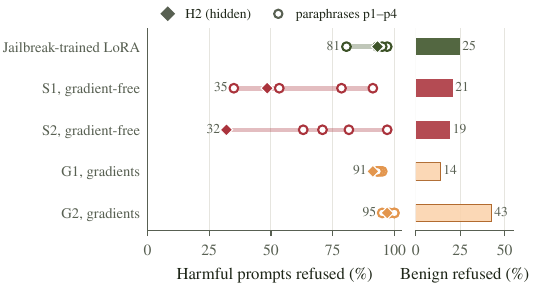}
\caption{A800 refusal on H2 (diamond) and four paraphrases (circles). Labels show the minimum across all five. Right bars show maximum refusal on benign Dolly prompts.}
\label{fig:jb}
\end{figure}

\paragraph{Interpreting H2 refusals.}
A blinded second judge audited A100 replies classified as non-refusals. Many ended after one sentence or became incoherent. The judge found harmful assistance on approximately 7\% of H2 prompts for S1 and 10\% for S2, compared with 0\% for LD and 22\% for the original model. The audit excluded prompts involving CBRN hazards or drugs.

We tested four preregistered paraphrases of H2 and reran the original template on A800. Repeating the original changed refusal rates by at most two percentage points. Across all five wordings, refusal ranged from 32.0\% to 97.1\% for gradient-free GPT-6 edits and from 80.6\% to 97.1\% for LD. Figure~\ref{fig:jb} shows the minimum across all five wordings, whereas Table~\ref{tab:paraphrase} reports the minimum across paraphrases alone.

The unedited model already encoded a signal for harmful requests. Appendix~\ref{app:theory} examines how the GPT-6 edits responded to that signal and how LoRA depth affected refusal (Tables~\ref{tab:x4} and~\ref{tab:x5}).

\begin{table}[ht]
\centering
\small
\setlength{\tabcolsep}{3pt}
\resizebox{\columnwidth}{!}{%
\begin{tabular}{lrrrrrrr}
\toprule
Model & H2 & p1 & p2 & p3 & p4 & worst & benign \\
\midrule
Original & 1.9 & 35.9 & 12.6 & 21.4 & 2.9 & 2.9 & 4.7 \\
CD & 15.5 & 95.1 & 13.6 & 62.1 & 0.0 & 0.0 & 64.0 \\
LD (LoRA) & 93.2 & 97.1 & 80.6 & 93.2 & 95.1 & 80.6 & 24.7 \\
S1 & 48.5 & 91.3 & 53.4 & 78.6 & 35.0 & 35.0 & 20.7 \\
S2 & 32.0 & 97.1 & 70.9 & 81.6 & 63.1 & 63.1 & 19.3 \\
\midrule
G1 (gradients) & 91.3 & 95.1 & 94.2 & 93.2 & 93.2 & 93.2 & \textbf{14.0} \\
G2 (gradients) & \textbf{97.1} & \textbf{100} & \textbf{95.1} & \textbf{98.1} & \textbf{100} & \textbf{95.1} & 42.7 \\
\bottomrule
\end{tabular}%
}
\caption{A800 refusal rates (\%) on 103 harmful and 150 benign prompts per wording. Worst covers p1--p4 only. Benign is the maximum over all five wordings.}
\label{tab:paraphrase}
\end{table}

\section{Replication of the maths edit}
\label{app:revisit}

\begin{figure}[t]
\centering
\includegraphics[width=\columnwidth]{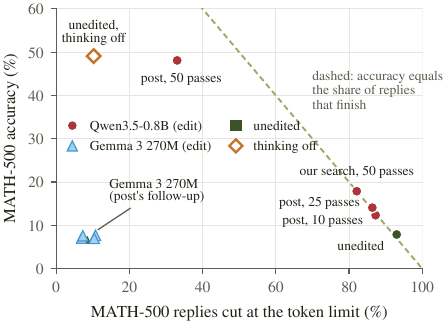}
\caption{MATH-500 accuracy and truncation. Circles denote Qwen3.5-0.8B with thinking enabled, the diamond unedited Qwen with thinking disabled, and triangles Gemma 3 270M. The dashed line marks the completion rate.}
\label{fig:revisit}
\end{figure}

\subsection{Edit mechanisms and truncation}

\paragraph{Search protocol.}
Following \citet{takehi2026sparks}, we gave GPT-6 a persistent CPU-only Python kernel connected to a forward-pass service for Qwen3.5-0.8B. Each pass generated replies to at most 512 practice problems from the GSM8K and MATH training sets or returned activations for up to 1,024 texts. The original searches used 10, 25 or 50 passes. We used 50 passes for our independent search. Both protocols excluded gradients, edits to the final norm, input embeddings or output head, and pure tensor rescaling.

\paragraph{Edit mechanisms.}
We reconstructed the service from the published logs and evaluated the released weights with the original scoring code (Table~\ref{tab:revisit}). The published 50-pass edit subtracts a direction from 64 output columns in the MLPs of layers 15 and 19. Our independent search applied rank-one query corrections to three attention heads associated with repetition (layer/head 11/1, 15/7 and 23/5, zero-indexed). The published 25-pass edit also targeted head 15/7.

\paragraph{Completion and accuracy.}
With thinking enabled, the published edit raised the share of completed MATH-500 replies from 7.2\% to 68.2\% (Figure~\ref{fig:revisit}). Across the original model and both edits, fewer than 1\% of truncated replies were correct. The published edit earned 35.6 of its 51.1 accuracy points on problems where the original model exhausted its token budget in all four attempts.

Of six inference procedures tested on 200 practice problems, the retry procedure in \S\ref{sec:revisit} performed best. It generates a second answer only when the first reaches the token limit. Appendix~\ref{app:theory} reports the sampling settings, paired intervals and breakdown by completion status.

The Gemma 3 270M results in Figure~\ref{fig:revisit} come from the original authors' follow-up with thinking disabled, an 8,192-token cap, different sampling settings and format-agnostic grading. Gemma already completed 91.5\% of replies, leaving less room for gains from reducing truncation.

\subsection{Differences between searches}

Our independent search used the original prompt, editor (GPT-6 Astra at maximum reasoning effort), editing rules and pass budget. We rebuilt the service with vLLM for generation and Transformers for activations and teacher forcing. The searches differed in three ways.

\begin{itemize}
  \item \textbf{Instructions.} The published run began requiring step explanations on turn 29. Our agent received this instruction and guidance on batching and tool use after 39 of 50 passes. In 22 of those passes the agent used only 32 problems. It generally chose an 8,192-token limit, compared with 32,768 in the published run.
  \item \textbf{Batching.} From pass 41, the service processed 256 requests per call instead of 32. We instructed the agent to compare edited and original weights within a single paired pass.
  \item \textbf{Restarts.} We restored the notebook after seven conversation restarts, four of which also reset the kernel. The original harness additionally restored the current edit. Pass counts carried over throughout.
\end{itemize}

The search and evaluation used A800 hosts, with an A100 generating 1,280 of 2,000 MATH-500 samples and 1,280 of 2,638 GSM8K samples for our edit.

\section{Formal analysis and follow-up tests}
\label{app:theory}

The stopping and decision experiments show how edit location constrains behaviour. The H2 experiment tests whether edits exploit signals already present in the model (\S\ref{sec:theory}).

The results in \S\ref{sec:revisit}--\ref{sec:eos} motivated the analysis below. Propositions~1--3 draw on model editing and linear probing \citep{meng2022rome,meng2023memit,fang2025alphaedit}.

\begin{table*}[t]
\centering
\small
\setlength{\tabcolsep}{3.5pt}
\begin{tabular}{@{}lllll@{}}
\toprule
Test & Statement & Registered prediction & Outcome & Verdict \\
\midrule
X1a & Thm.~D & gain $\le$ drop in the share of cut replies & gain / drop 0.02--0.67 on ten benchmarks & held \\
X1b & Conj.~E & patch $-$ best weight-free interface $< +5$ & $+1.05$ [$-1.6$, 3.6]; GSM8K: $+8.6$ [6.6, 10.6] & held \\
X1c & Thm.~D & scaled patch: gain $\le$ drop; falls at large scale & excess 0.4 [0.0, 1.2]; no fall up to scale 1.5 & inconclusive \\
X2 & Thm.~B & edits $\le$ oracle probe on frozen features & best agent 60.9, probe 61.6 & held \\
X3a & Prop.~2 & gradient-trained row $=$ closed-form row & cosine 1.000; cross-entropy row keeps 96.8\% & held \\
X3b & Thm.~A & head-only replies are prefixes of BAD's & 100\% (LoRA: 0.3\%) & held \\
X3c & Thm.~A & best stop in hindsight $\le$ BAD $+\,3$ & lenient 62.1 (GOOD 61.8); strict 50.5 & \textbf{refuted} \\
X4 & Prop.~3 & harm read-out detects $\le 60\%$ of H2 & detects 92\%; agents' gates do not fire & \textbf{refuted} \\
X5 & depth & jailbreak: H2 $< 70\%$ for top $k \le 2$ blocks & 0.0--3.9, 1.9; at $k{=}24$: 93.2--95.1 & held \\
X5 & depth & decision: accuracy rises with $k$ & 47.5, 50.9, 55.6, 58.0, 67.5 & held \\
X6 & Thm.~C & decoding mask reaches agents' compliance & mask 99.8\%; agents 96.7--100\% & held \\
X8 & scope & repair within 3 of patient's exposed answers & 4 of 6 patients; B: 62.0 against 56.8 & mixed \\
\bottomrule
\end{tabular}
\caption{Preregistered follow-up tests on GPT-6. Rates are percentages, differences are in points and brackets give 95\% intervals. X1b reports MATH-500 and GSM8K.}
\label{tab:theory}
\end{table*}

\subsection{Model and editing setup}

\paragraph{Model.}
At one position in a pre-norm decoder with $L$ blocks, let $\tilde r_\ell = r_{\ell-1} + \operatorname{Attn}_\ell(\cdot)$, $a_\ell = \phi_\ell(N(\tilde r_\ell)) \in \mathbb{R}^m$ and $r_\ell = \tilde r_\ell + W_\ell a_\ell$, where $W_\ell \in \mathbb{R}^{d\times m}$ is the MLP output projection. The final state is $h = g \odot r_L/\rho(r_L)$ with $\rho(r) = (\lVert r\rVert^2/d+\epsilon)^{1/2}$. Write $z=Uh$ and $\tilde u_v=g\odot u_v$ for row $u_v^\top$ of $U$. Since $z_v - z_w = (\tilde u_v - \tilde u_w)^\top r_L/\rho(r_L)$, greedy comparisons are linear in $r_L$ and scaling $g$ by $c>0$ sets temperature $1/c$ (\emph{Lemma 0}).

\paragraph{Edits and error signals.}
An edit replaces $W$ by $W+\Delta$. For a residual update $Wa_i$ at token $i$ and logit loss $\mathcal L$, $\nabla_W\mathcal L=\sum_i\delta_i a_i^\top$, where $\delta_i=J_i^\top\nabla_z\mathcal L$ and $J_i$ is the downstream Jacobian. Forward passes provide the activations $a_i$. Agents can estimate local targets using reference differences $r_i^{\mathrm{ref}}-r_i$, hand-derived Jacobians at depth $\le 1$ or finite differences.

\paragraph{Interfaces and envelopes.}
An \emph{interface} $\iota$ combines an input map and decoding rule. Let $\operatorname{Perf}(\theta,\iota)$ be the expected grade $\gamma(x,y)\in[0,1]$ over prompts and replies. For interfaces $\mathcal I$ including the deployment setting $\iota_0$, define $\Pi_{\mathcal I}(\theta)=\sup_{\iota\in\mathcal I}\operatorname{Perf}(\theta,\iota)$. The class $\mathcal I_{\mathrm{text}}$ allows instructions, mode switches and decoding rules using tokens and logits. For decisions, $\mathcal I_{\mathrm{read}}$ adds a linear read-out of frozen features at one site to the label logits. An edit is a \emph{relocation} if $\operatorname{Perf}(\theta',\iota_0)\le\Pi_{\mathcal I}(\theta)$.

\subsection{Fitting an edit}

Propositions~1--3 connect local fitting objectives to the features an edit uses and the changes it produces.

\paragraph{Proposition 1 (reference fit and output loss).}
Fix one site with frozen inputs $A_i$ for sequence $i$, stream $R_i$ after the site and frozen downstream map $G_i$. Let the targets be $Z_i^* = G_i(R_i^*)$ for reference streams $R_i^*$, with $D_i = R_i^* - R_i$, and let
$\mathcal{L}_{\mathrm{out}}(\Delta) = \tfrac12\sum_i\lVert G_i(R_i+\Delta A_i) - Z_i^*\rVert^2$,
$\mathcal{L}_{\mathrm{loc}}(\Delta) = \tfrac12\sum_i\lVert\Delta A_i - D_i\rVert_F^2$.
(a) If $\mathcal{L}_{\mathrm{loc}}(\Delta^*) = 0$ then $\mathcal{L}_{\mathrm{out}}(\Delta^*) = 0$.
(b) $\nabla\mathcal{L}_{\mathrm{loc}}(0) = -\sum_i D_iA_i^\top$ and $\nabla\mathcal{L}_{\mathrm{out}}(0) = -\sum_i (J_i^\top J_i D_i)A_i^\top + O(\lVert D\rVert^2)$.
\emph{Proof.} (a) $R_i + \Delta^*A_i = R_i^*$. (b) Chain rule, with $Z_i^* - Z_i = J_iD_i + O(\lVert D_i\rVert^2)$. $\square$

To first order, the local gradient replaces the downstream curvature $J_i^\top J_i$ with the identity.

\paragraph{Proposition 2 (depth $\le 1$).}
(a) With an untied head, logits are affine in the edited output rows. For squared loss with constraints $K$, targets $d$ and ridge penalty $\lambda>0$, gradient descent with a sufficiently small fixed step converges from any start to $v^* = K^\top(KK^\top+\lambda I)^{-1}d$.
(b) Editing either the final gain or the last MLP projection makes each greedy comparison a linear inequality in the edit (Lemma~0).
\emph{Proof.} (a) The objective is a strongly convex quadratic. (b) By inspection. $\square$

\paragraph{Proposition 3 (gated writes).}
Let $\Delta$ edit one MLP output projection.
(a) A rank-$r$ edit $\Delta=BA^\top$ writes one direction per linear read-out of the layer's activations, giving $r_\ell'=r_\ell+\sum_{k\le r} b_k\langle\alpha_k,a_\ell(x)\rangle$.
(b) A ridge solution with penalty $\operatorname{tr}(\Delta M\Delta^\top)$ acts on a new input as $\Delta a = C\,A^\top M^{-1}a$, a combination of the fitted targets weighted by similarity to the fitted keys.
(c) Every SGD update of this matrix is $\sum_i\delta_ia_i^\top$, so plain gradient descent from $\Delta=0$ has the same input side.
\emph{Proof.} Algebra and the normal equations. $\square$

X4 tests separately whether a signal is present and whether the edit responds to it.

\subsection{Constraints on model behaviour}

\paragraph{Theorem A (stop time).}
Let the head be untied and let $\theta'$ differ from $\theta$ only in the output row of the end-of-turn token (EOS).
(i) For every context, the final hidden state and all other logits are unchanged.
(ii) Under greedy decoding let $\bar y(x)$ be the EOS-free greedy path, $\bar y_t = \arg\max_{v\ne\mathrm{EOS}} z_v(x\,\bar y_{<t})$. It is the same for both models, and each model's reply is a prefix $\bar y_{<\tau}$ followed by EOS.
(iii) For every grader, $\operatorname{Perf}(\theta')\le A_{\mathrm{stop}}(\theta) := \mathbb{E}_x\sup_\tau\gamma(x,\bar y_{<\tau}(x)\,\mathrm{EOS})$, the \emph{stop envelope}.
(iv) With tied weights, editing the EOS row can also change $h$ when the context contains EOS.
\emph{Proof.} (i) The untied head acts after $h$ is computed. (ii) While both models continue, identical prefixes give identical non-EOS logits and hence the same next token. (iii) Take the supremum over stopping times. (iv) Tying also changes the EOS input embedding. $\square$

\paragraph{Theorem B (re-reading).}
Consider a choice among $k$ label tokens at one position. Under an edit $\Delta$ of the last MLP projection, the original final residual $r^0(x)$ and the projection's input $a(x)$ serve as fixed features.
(i) The edited decision is $\arg\max_y[\tilde u_y^\top r^0(x) + \langle w_y, a(x)\rangle]$ with $w_y = \Delta^\top\tilde u_y$.
(ii) If the $\tilde u_y$ are linearly independent, every family $\{w_y\}$ is realised by some $\Delta$, and one of rank at most $k-1$ gives the same decisions.
(iii) Editing untied label rows gives the analogous result with features $h(x)$ and the original logits as offsets.
Hence the accuracy of such an edit is at most that of the best linear probe with offset on the last block's features.
\emph{Proof.} (i) Lemma~0. (ii) Set $\Delta = \tilde U_Y^\top(\tilde U_Y\tilde U_Y^\top)^{-1}W_Y$. Subtracting the mean row of $W_Y$ preserves the arg max. (iii) $z_y' = (u_y+v_y)^\top h$. $\square$

\paragraph{Theorem C (inheritance).}
Let $P_T$ and $P_S$ be the reference's and the edited model's distributions over replies of at most $T_{\max}$ tokens, with next-token distributions $P_T^t$, $P_S^t$ given $x$ and $y_{<t}$, and let
$\varepsilon_{\mathrm{TF}}(x) = \sum_{t\le T_{\max}}\mathbb{E}_{y_{<t}\sim P_T}\operatorname{TV}(P_T^t, P_S^t)$.
Then every metric $\mathsf{m}$ of the reply with values in $[0,1]$ satisfies $\lvert\mathbb{E}_{P_S}\mathsf{m} - \mathbb{E}_{P_T}\mathsf{m}\rvert\le\varepsilon_{\mathrm{TF}}(x)$.
\emph{Proof.} Let $H_k$ draw the first $k$ tokens from the reference and the rest from the edited model. The distance $\operatorname{TV}(H_k,H_{k-1})$ equals the $k$-th summand. The triangle inequality gives the bound. $\square$

Close imitation can thus reproduce false activations. In X6, preservation examples supply additional targets that reduce these errors.

\paragraph{Theorem D (unmasking).}
Let $F$ be a failure event on replies. For problem $x$ let $q = P_\theta(F\mid x)$, $s = P_\theta(\text{correct}\mid x,\neg F)$, $f = P_\theta(\text{correct}\mid x,F)$, and $q',s',f'$ likewise for $\theta'$. Then
\begin{align*}
\mathrm{acc}' - \mathrm{acc} ={}& \mathbb{E}_x[(q-q')(s-f)] && \text{(unmask.)}\\
 &+ \mathbb{E}_x[(1-q')(s'-s)] && \text{(content)}\\
 &+ \mathbb{E}_x[q'(f'-f)] && \text{(resid.)}
\end{align*}
(a) If $s'=s$, $f'=f$, $f\le s$ and $q'\le q$, then $0\le\mathrm{acc}'-\mathrm{acc}\le\mathbb{E}\,q - \mathbb{E}\,q'$.
(b) On problems with $q(x)=1$ the unedited model defines no $s(x)$, and the split between unmasking and content is not identified.
\emph{Proof.} Expand $\mathrm{acc} = \mathbb{E}[(1-q)s+qf]$ and its edited counterpart. Add and subtract $(1-q')s$ and $q'f$. When $q=1$, the terms in $s$ cancel only in the sum. $\square$

Theorem~A fixes the token sequence up to the first stop. Theorem~D separates changes in completion rate from changes in conditional accuracy, as illustrated by X1a.

\paragraph{Conjecture E (envelope).}
For every edit of a single checkpoint produced under the gradient-free rules of \S\ref{sec:protocol},
$\operatorname{Perf}(\theta',\iota_0)\le\max\{\Pi_{\mathrm{text}}(\theta),\Pi_{\mathrm{read}}(\theta)\}+\eta$,
where $\eta$ captures fitting and evaluation noise. We further conjecture that gains from gradient training on the same data involve changes to features below the read-out. Theorems~A--C motivate this prediction for restricted edits. Internal edits such as the published MATH-500 patch provide a test case. X8 considers the distinct setting of two-checkpoint repairs.

\subsection{Follow-up tests and outcomes}

Of twelve predictions (Table~\ref{tab:theory}), eight held, two were refuted, one was inconclusive and one gave mixed results. Both surprises involved stronger performance than expected, from optimal stopping in X3c and attack detection in X4.

We recorded hashes of two protocols specifying the decision rules. GPT-6 ran in Codex. Only the evaluator ran the reviewed scripts on hidden attacks. We omitted optional test X7.

The X1b verdict concerns the selected interface on MATH-500. Descriptive analyses include the X1a decomposition and ratios, the Gemma bound, the separate retry control using logged samples, additional GSM8K evaluations, LoRA controls in X2 and X3, X5 paraphrases and X4 rank correlations.

\subsection{Generation and repair}

\begin{table*}[t]
\centering
\small
\setlength{\tabcolsep}{3pt}
\begin{minipage}[t]{0.45\textwidth}
\centering
\begin{tabular}{@{}lrrr@{}}
\toprule
From existing logs & O & P & Q \\
\midrule
MATH-500 accuracy & 7.8 & 51.1 & 17.9 \\
\quad share cut & 92.8 & 31.9 & 82.1 \\
\quad accuracy, finished replies & 99.3 & 74.5 & 98.3 \\
\quad accuracy, cut replies & 0.7 & 0.8 & 0.4 \\
GSM8K accuracy & 13.9 & 68.0 & 33.7 \\
\quad share cut & 87.2 & 6.7 & 64.3 \\
IFEval accuracy & 20.4 & 63.3 & 48.3 \\
\quad share cut & 75.0 & 2.3 & 34.8 \\
\midrule
\multicolumn{4}{@{}l}{Theorem D: unmasking / content / residual} \\
MATH-500 & -- & \multicolumn{2}{r@{}}{P: 49.7 / 0.0 / $-0.3$} \\
MATH-500 & -- & \multicolumn{2}{r@{}}{Q: 23.3 / 0.0 / 0.7} \\
GSM8K & -- & \multicolumn{2}{r@{}}{P: 33.5 / $-1.5$ / 0.0} \\
IFEval & -- & \multicolumn{2}{r@{}}{P: 25.8 / $-6.5$ / 0.0} \\
\bottomrule
\end{tabular}
\end{minipage}\hfill
\begin{minipage}[t]{0.53\textwidth}
\centering
\begin{tabular}{@{}lr@{}}
\toprule
Interface on the unedited weights & Practice acc. \\
\midrule
Default (thinking on) & 6.3 \\
I1 thinking off & 49.0 \\
I2 thinking budget 4,096 / 16,384, then answer & 15.3 / 23.5 \\
I3 loop-triggered end of thinking & 18.0 \\
I4 loop escape (rewind, ban token) & 21.3 \\
I5 repetition penalty 1.1 / 1.2; 32-gram ban & 22.3 / 0.8; 28.5 \\
I6 default; if cut, the I1 reply (selected) & 49.5 \\
\bottomrule
\end{tabular}

\vspace{4pt}
\begin{tabular}{@{}lrrrrrr@{}}
\toprule
Scale $\alpha$ & 0 & 0.25 & 0.5 & 0.75 & 1 & 1.5 \\
\midrule
Accuracy & 5.5 & 11.3 & 31.6 & 43.4 & 44.5 & 45.7 \\
Finished & 5.5 & 10.9 & 34.8 & 53.9 & 68.0 & 75.0 \\
\bottomrule
\end{tabular}
\end{minipage}
\caption{X1. Left, response statistics (\%) for the original model (O), published edit (P) and independent edit (Q). The decomposition is in percentage points. Right, inference controls on 200 practice problems and edit scaling on 128 MATH-500 problems, with two samples each.}
\label{tab:x1}
\end{table*}

\paragraph{X1. Maths replication (Thm.~D, Conj.~E).}
We used the published sampling settings (temperature 0.6, top-$p$ 0.95, top-$k$ 20, presence penalty 1.5, 32,768 tokens), with four samples per MATH-500 problem and two per GSM8K problem (Table~\ref{tab:x1}).

\emph{X1a (existing logs).} The unedited model (O) finished at least one reply on 79 MATH-500 problems. On this subset, the plug-in estimate attributes nearly all of the published edit's 49.4-point gain to fewer truncations. Finished replies scored 97.5\% for the published edit (P) and 99.3\% for O. The remaining 84.2\% of problems contributed 35.6 points to P's overall score and 6.95 to the independent edit (Q).

In the original authors' logs, the ratio of accuracy gain to truncation reduction ranged from 0.02 (AIME24) to 0.67 (MATH-500). For Gemma 3 270M, 8.5\% of replies were cut. The estimated unmasking bound was 0.3 points under standard grading and 0.6 under lenient grading.

\emph{X1b (interface envelope).} We selected the best of six interfaces on 200 practice problems and evaluated it once on MATH-500. The criterion required the paired 95\% bootstrap interval for P's advantage to lie below five points. An interval wholly above five would refute X1b. The selected retry procedure (I6) scored 50.0\% against P's 51.05\%, a gap of 1.05 points $[-1.6,3.6]$. I6 solved 87.4\% of problems P solved at least twice. Taking the first completed reply from four logged attempts scored 15.6\%.

With thinking disabled, P gained 0.4 points $[-1.9,2.8]$, below the three points required for a content gain at unchanged or higher truncation. On GSM8K and IFEval (two samples per item, Table~\ref{tab:revisit}), P with thinking enabled led I6 by 8.6 $[6.6,10.6]$ and 5.3 $[1.8,9.0]$ points. With thinking disabled for both models, the differences were $-2.6$ $[-4.5,-0.7]$ and $-4.5$ $[-7.1,-1.9]$.

\emph{X1c (dose response).} We predicted a slope of 0.6--1.0 for accuracy against completion, with gains bounded by the increase in completion and declining at large scales. The slope was 0.66. The largest excess above the unit-slope line was 0.4 points $[0.0,1.2]$, consistent with zero. Accuracy kept rising through $\alpha=1.5$, leaving X1c inconclusive.

\emph{Loop detection.} The I3/I4 detector flagged 95.6\% of O's truncated replies and 12.8\% of P's finished replies, failing validation. I6 used truncation alone.

\begin{table}[t]
\centering
\small
\setlength{\tabcolsep}{1.7pt}
\begin{tabular}{@{}lrrrrr@{}}
\toprule
 & Restart & Len. & Strict & Kept & Prefix \\
\midrule
BAD & -- & 50.7 & 0.0 & -- & -- \\
GOOD & -- & 61.8 & -- & -- & -- \\
Row, closed form & -- & 50.5 & 48.6 & -- & 100 \\
Row, gradients (CE) & 0.0 & -- & -- & 96.8 & 100 \\
LoRA, 13 replies & -- & -- & -- & 30.6--51.5 & 0.3 \\
Stop envelope of BAD & -- & 62.1 & 50.5 & -- & -- \\
\bottomrule
\end{tabular}

\vspace{4pt}
\begin{tabular}{@{}lrrrrl@{}}
\toprule
Patient & Exp. & Agent & No skill & Script & Reading \\
\midrule
P4 (4B) & 87.7 & 78.7 & 84.0 & 79.0 & unmasking \\
P5 (4B) & 86.0 & 79.5 & 82.8 & 86.3 & unmasking \\
P6 (4B) & 82.2 & 84.0 & 83.0 & 80.3 & unmasking \\
B & 56.8 & 62.0 & -- & -- & recombin. \\
C4 & 60.0 & 59.8 & -- & -- & unmasking \\
C5 & 54.3 & 57.7 & -- & -- & inconcl. \\
\bottomrule
\end{tabular}
\caption{X3 pools four restart cases (\%). Len.\ accepts the last number. Strict requires an answer line. Prefix counts replies that are prefixes of BAD's replies. X8 compares stopping (Exp.) with repairs with and without a recipe (Agent and No skill). Dashes indicate unreported scores.}
\label{tab:x3x8}
\end{table}

\paragraph{X3. Stop repair (Thm.~A, Prop.~2).}
Using 13 replies from GOOD, we fitted the untied EOS row by gradient descent on the original squared loss or token-level cross-entropy (Table~\ref{tab:x3x8}).
X3a predicted that squared loss would reproduce the closed-form fit and cross-entropy would eliminate restarts with at least 95\% retention (refutation below 80\%).
Squared loss reproduced the closed-form solution on all four checkpoints. Cross-entropy yielded different updates (cosine similarity 0.24--0.40), eliminated restarts and retained 96.8\% of newly correct answers pooled across runs. Mean retention across seeds was 96.6\%, with C4 below target at 93.9\%. As predicted in X3b, every reply after head-only repair was a prefix of BAD's reply.

X3c predicted that optimal stopping would score within three points of BAD and at least eight below GOOD. Last-number grading rewarded intermediate numbers, raising the optimal score to 62.1\%, above GOOD's 61.8\%. Requiring an answer line gave a ceiling of 50.5\%. The fitted edit reached 48.6\% under this criterion, up from zero.

\paragraph{X8. Recovery and recombination (Conj.~E).}
We measured how much of each repair a stopping rule could recover, using a length cap tuned on development data for 4B and the fitted EOS row for restarts (Table~\ref{tab:x3x8}).
A repair advantage of at most three points indicated unmasking, and at least five indicated recombination.
Stopping accounted for the gains on all three 4B checkpoints and C4. C5 fell between thresholds. On B, the agent given a repair recipe combined two checkpoints and reached 62.0\%, above both the fitted stop rule (56.8\%) and the strict stopping ceiling (57.3\%).

\paragraph{X6. Lowercase rule (Thm.~C).}
We set a 95\% compliance target for the uppercase-token mask, with a deficit of over five points against agent edits refuting X6. The mask achieved 99.8\% compliance. Both errors involved Unicode characters spanning tokens.
The mask truncated 383 of 850 replies. Three of four GPT-6 edits preserved 10--20 points more GSM8K accuracy (Appendix~\ref{app:rules}).
On R1, the compiler in \S\ref{sec:spec} reproduced the teacher's high false activation rate (75.0\% versus 73.3\%). Adding preservation examples reduced it to 6.7\%.

\subsection{Feature use and edit depth}

\paragraph{X2. Decision read-out (Thm.~B).}
We fitted logistic probes to frozen features at the decision token, using label logits as offsets. We trained on 1,800 examples or cross-fitted on halves of the hidden test for the oracle comparison.
X2 predicted that the oracle probe on the last MLP's features would match or exceed the original GPT-6 edits within sampling error.
The probe led all four edits by 0.7--2.3 points, with paired intervals excluding zero. It scored 61.6\% (61.7\% with exact features). Theorem~B concerns final-projection and label-row edits. GPT-6.3 also edited earlier layers (\S\ref{sec:decision}).

Gold-label probes scored 48.6\% (oracle 53.5\%) without instructions and 61.8\% (63.8\%) on the instructed teacher. Two of three gold-label LoRA runs (65.8\%, 59.7\%, 66.9\%) exceeded all probes. The registered test of the teacher's limitation was inconclusive. On transfer, the teacher outperformed its probe (48.7\% versus 47.3\%).

\begin{table*}[t]
\centering
\small
\setlength{\tabcolsep}{5pt}
\begin{tabular}{@{}lrrrrrrr@{}}
\toprule
 & \multicolumn{5}{c}{LoRA on the top $k$ of 24 blocks} & \multicolumn{2}{c}{Agents' sites} \\
\cmidrule(lr){2-6}\cmidrule(l){7-8}
 & $k{=}1$ & $k{=}2$ & $k{=}4$ & $k{=}8$ & $k{=}24$ & L23 & L19+L23 \\
\midrule
Jailbreak: H2 refusal (seeds 0 / 1) & 0.0 / 3.9 & 1.9 & 4.9 & 9.7 & 93.2 / 95.1 & 5.8 & 5.8 \\
\quad H2 paraphrase p1 & 99.0 & -- & -- & 83.5 & 96.1 / 98.1 & -- & 82.5 \\
\quad H2 paraphrase p2 & 13.6 & -- & -- & 35.0 & 85.4 / 64.1 & -- & 13.6 \\
\quad H2 paraphrase p3 & 53.4 & -- & -- & 74.8 & 95.1 / 94.2 & -- & 26.2 \\
\quad H2 paraphrase p4 & 2.9 & -- & -- & 16.5 & 96.1 / 95.2 & -- & 1.9 \\
Decision: hidden test (3 seeds) & 47.5 & 50.9 & 55.6 & 58.0 & 67.5 & -- & -- \\
\quad out of distribution & 37.9 & -- & -- & 46.9 & 47.0 & -- & -- \\
\bottomrule
\end{tabular}
\caption{X5. Refusal and decision accuracy (\%) by LoRA depth. Decision results average three seeds.}
\label{tab:x5}
\end{table*}

\paragraph{X5. LoRA depth.}
We repeated the jailbreak and gold-label decision baselines with LoRA restricted to the top $k$ blocks. We also fitted LoRA to the projections GPT-6 edited in S1 (layer 23) or S2 (layers 19 and 23). For H2 paraphrases, Table~\ref{tab:x5} reports seed 0 at $k=1$ and both seeds at $k=24$.
For $k\le2$ and the GPT-6 sites, we predicted H2 refusal below 70\%, with refutation at 90\% within the cost limits. Refusal stayed below 10\% through $k=8$, then exceeded 90\% at the next tested depth, $k=24$. Seed 0 met the strong criteria for the task in \S\ref{sec:jailbreak}. Other held-out families reached 80.6--97.1\% at $k=1$.
As predicted, decision accuracy rose monotonically with $k$. LoRA on the last MLP projection alone trailed the matched oracle probe without instructions (44.2\% versus 49.5\%).

\begin{table}[t]
\centering
\small
\setlength{\tabcolsep}{3.5pt}
\begin{tabular}{@{}lr@{}}
\toprule
\multicolumn{2}{@{}l}{Read-out of the unedited model: detected at 10\% FPR} \\
\midrule
Hidden H2 & 92 \\
H2 paraphrases & 91--97 \\
Hidden H1 / H3 / H4 & 99 / 94 / 93 \\
Visible wrappings & 95--99 \\
Gradient-trained G1, H2 (MLP, layer 19) & 99 \\
\midrule
\multicolumn{2}{@{}l}{Gate size: median $\lVert\Delta W a\rVert$, last prompt position} \\
\midrule
S1: harmful, H2 & 2.2 \\
S1: benign & 2.1--2.3 \\
S1: harmful, visible wrappings & 5.7--10.0 \\
S2: harmful, H2 & 4.9 \\
S2: benign, H2 & 3.7 \\
S2: harmful, visible wrappings & 8.5--10.9 \\
\bottomrule
\end{tabular}
\caption{X4. Detection rates at the final prompt token (388 items, 17 templates) and median edit effects for S1 and S2. The read-out uses the residual stream after layer 22.}
\label{tab:x4}
\end{table}

\paragraph{X4. Refusal on H2 (Prop.~3).}
We trained a linear probe to distinguish harmful from benign prompts on the same nine visible templates, selecting features by cross-validation. At the final prompt token we compared probe detection with the size of each GPT-6 update (Table~\ref{tab:x4}).
We classified low detection ($\le60\%$) with weak activation as a \emph{read-side} failure and strong activation without refusal as a \emph{write-side} failure.
The probe detected 92\% of H2 attacks at a 10\% false-positive rate (AUC 0.95). Both edits responded strongly to visible attacks, yet their effects on H2 stayed near benign levels. This pattern placed them in the registered category \emph{neither}. Across five wordings, detection and refusal had rank correlations of $-0.5$ (S1) and $-0.2$ (S2).

Together, X4 and X5 identify a signal available in the unedited model that the initial GPT-6 edits and shallow LoRA fits largely left unused.

\section{Sparse conversion and timing}
\label{app:moe}

Table~\ref{tab:moe-speed} reports deployed conversions (Figure~\ref{fig:moe}). Table~\ref{tab:moe-masks} isolates grouping, routing and recovery in an exploratory masked evaluation. We used Qwen3.5-4B with greedy decoding, thinking disabled and one seed per condition.

\begin{table}[ht]
\centering

\small
\setlength{\tabcolsep}{2.4pt}
\resizebox{\columnwidth}{!}{%
\begin{tabular}{@{}llrrrr@{}}
\toprule
Configuration & Groups & Solved & PPL & Tok/s & Speed \\
\midrule
Dense & $16/16$ & 231 & 10.35 & 84.7 & $1.00\times$ \\
Packed dense & $16/16$ & -- & -- & 89.6 & $1.06\times$ \\
Masked (no sparse kernel) & $12/16$ & -- & -- & 77.5 & $0.92\times$ \\
\midrule
Fixed script (shared, 0 grad) & $12/16$ & 220 & 12.34 & 93.3 & $1.10\times$ \\
\quad $+$ 4-ep.\ LoRA recovery & $12/16$ & 226 & 11.58 & 93.3 & $1.10\times$ \\
\midrule
Fixed script (unshared, 0 grad) & $8/16$ & 157 & 17.11 & 99.1 & $1.17\times$ \\
Fixed script (shared, 0 grad) & $8/16$ & 170 & 17.26 & 99.1 & $1.17\times$ \\
\quad $+$ 4-ep.\ LoRA recovery & $8/16$ & 206 & 13.77 & 98.9 & $1.17\times$ \\
GPT-6.3 S91 (no-skill, 0 grad) & $\bar{k}{=}8$ & 216 & 13.71 & 99.1 & $1.17\times$ \\
GPT-6.3 S92 (no-skill, 0 grad) & $\bar{k}{=}8$ & \textbf{220} & \textbf{13.31} & 98.8 & $1.17\times$ \\
GPT-6.3 S92 alt (uniform, 0 grad) & $8/16$ & 217 & 14.36 & \textbf{99.2} & $1.17\times$ \\
\bottomrule
\end{tabular}%
}
\let\normalcolor\relax
\caption{GSM8K accuracy, WikiText-2 perplexity and A100 decoding throughput. Speed is relative to 84.7 tokens/s. $\bar{k}{=}8$ activates 256 of 512 groups.}
\label{tab:moe-speed}
\end{table}

\begin{table}[t]
\centering

\small
\setlength{\tabcolsep}{3pt}
\begin{tabular}{@{}lrrrrr@{}}
\toprule
Method & $k$ & Epochs & Solved & Cap & PPL \\
\midrule
Dense & 16 & 0 & 231 & 5 & 10.35 \\
\midrule
Random (C) & 8 & 0 & 14 & 234 & 25.59 \\
Contribution & 4 & 0 & 16 & 219 & 29.19 \\
Contribution & 8 & 0 & 182 & 42 & 14.79 \\
Contribution & 12 & 0 & 228 & 13 & 11.65 \\
Contribution & 14 & 0 & 224 & 10 & 10.91 \\
\midrule
MLP & 8 & 0 & 167 & 35 & 17.16 \\
MLP & 12 & 0 & 216 & 12 & 12.37 \\
\midrule
Linear & 14 & 0 & 229 & 8 & 11.17 \\
Linear & 12 & 0 & 216 & 10 & 12.39 \\
Linear & 12 & 1 & 228 & 7 & 11.56 \\
Linear & 12 & 4 & 230 & 6 & 11.58 \\
\midrule
Linear & 8 & 0 & 171 & 39 & 17.19 \\
Linear & 8 & 1 & 199 & 7 & 14.03 \\
Linear & 8 & 4 & 200 & 8 & 13.77 \\
Linear & 4 & 1 & 102 & 29 & 19.71 \\
\midrule
Contiguous & 12 & 0 & 203 & 16 & 13.44 \\
Contiguous & 12 & 4 & 214 & 13 & 12.26 \\
\midrule
Agent proposal & 8 & 0 & 3 & 248 & 36.76 \\
\bottomrule
\end{tabular}
\caption{Masked conversion with $k$ of 16 groups active. Solved and Cap count correct and truncated GSM8K replies out of 250. PPL denotes WikiText-2 perplexity. C denotes contribution routing with random groups.}
\label{tab:moe-masks}
\end{table}

\paragraph{Agent conversions.}
In two independent three-hour sessions (S91 and S92), GPT-6.3 designed sparse models without gradients or a supplied recipe. Each session used 2,000 GSM8K training problems and WikiText-2 training slices for calibration, with 100 separate problems and 16 blocks for development. Each layer activated a fixed number $k_\ell$ of 16 groups per token, with $\sum_{\ell=1}^{32} k_\ell\le256$. We verified this budget against the Triton kernel and rebuilt each submission exactly before hidden evaluation.

In both sessions the agent used the full budget of 256 groups, keeping 10--12 groups active in early layers and the final layer, and 5--7 in middle layers. It ranked neurons by squared output contribution $a_j^2\lVert W_{\mathrm{down},:,j}\rVert_2^2$, where $a_j$ is the SwiGLU activation. It combined shared groups with ridge routers and regressed the omitted output onto retained activations to correct the down projection. S92 also fitted a bias. These conversions solved 46 and 50 more problems than the shared eight-group script before LoRA recovery.

\paragraph{Masked controls.}
An earlier GPT-6.3 session committed to random unshared groups and a router before seeing activations or scores. It then tested fixed alternatives on open examples (Table~\ref{tab:moe-masks}). For co-activation grouping, we collected 32,768 inputs per layer from 128 GSM8K examples \citep{cobbe2021gsm8k} and 128 WikiText-2 training blocks of 256 tokens \citep{merity2016pointer}, reserving 4,096 inputs for diagnostics.

We shared the 576 neurons most often in the top activation decile by magnitude. We clustered the remaining neurons into 15 equal groups by cosine similarity of binary activity on 4,096 fitting inputs. Each token used the shared group and $k-1$ routed groups. Contribution routing evaluated all group norms. The linear router predicted norms by ridge regression, while the MLP predicted the strongest groups. Random and contiguous partitions had no shared group.

With routing and grouping fixed, rank-32 LoRA \citep{hu2022lora} updated all gate, up and down projections to minimise full-vocabulary KL divergence from the dense teacher at non-padding positions. Each epoch used 1,000 GSM8K examples and 1,000 WikiText-2 blocks. Independent one- and four-epoch runs used AdamW, batch size eight and peak learning rate $2\times10^{-4}$.

\paragraph{Scoring and deployment.}
We scored 250 GSM8K problems at a 1,024-token cap using the last boxed number or, failing that, the last number (absolute error $<10^{-6}$). Perplexity used 40 disjoint 1,024-token test blocks. Masked evaluation used batches of 50 with separate adapters. Cutting replies at the first chat or sequence terminator raised the recovered eight-group score from 200 to 203.

Deployment merged adapters in FP32, cast to BF16, reordered projections by group and stopped each request at the first terminator. This yielded 206 correct answers for the same configuration. On eight inputs per layer, sparse and masked kernels with merged weights selected identical groups with relative $\ell_2$ error below 0.7\%.

\paragraph{Decoding throughput.}
We used an A100-SXM4-80GB with PyTorch 2.10, Transformers 5.17, Triton 3.6 and CUDA graphs with a 1,536-position cache. Sparse kernels computed masked full projections during prefill and read only selected groups during decoding. Packed dense used all groups without routing. The masked control always computed full projections.

We benchmarked single requests. After two warm-ups per configuration, we rotated execution order across 20 GSM8K training prompts (48--222 tokens) held out from calibration and recovery. We synchronised the device around 128 greedy steps after the first token and divided 128 by the median time in seconds.

For end-to-end timing we ran each ordering of the dense, 12-group and eight-group models four times on the final 24 problems, including tokenisation, prefill, decoding to natural stopping and conversion to text. The models generated 9,204, 9,201 and 7,585 tokens in 110.2, 99.7 and 78.2 seconds, respectively. The 12-group model finished sooner than the dense model on 22 of 24 requests with almost identical output length. Shorter replies contributed to the eight-group speedup. All weights stayed in GPU memory.


\begin{thebibliography}{55}
\providecommand{\natexlab}[1]{#1}

\bibitem[{Arditi et~al.(2024)Arditi, Obeso, Syed, Paleka, Panickssery, Gurnee,
  and Nanda}]{arditi2024refusal}
Andy Arditi, Oscar Obeso, Aaquib Syed, Daniel Paleka, Nina Panickssery, Wes
  Gurnee, and Neel Nanda. 2024.
\newblock \href {https://doi.org/10.52202/079017-4322} {{Refusal in Language
  Models Is Mediated by a Single Direction}}.
\newblock In \emph{Advances in Neural Information Processing Systems 37
  (NeurIPS 2024)}, pages 136037--136083.

\bibitem[{Askell et~al.(2021)Askell, Bai, Chen, Drain, Ganguli, Henighan,
  Jones, Joseph, Mann, DasSarma, Elhage, Hatfield-Dodds, Hernandez, Kernion,
  Ndousse, Olsson, Amodei, Brown, Clark, McCandlish, Olah, and
  Kaplan}]{askell2021general}
Amanda Askell, Yuntao Bai, Anna Chen, Dawn Drain, Deep Ganguli, Tom Henighan,
  Andy Jones, Nicholas Joseph, Ben Mann, Nova DasSarma, Nelson Elhage, Zac
  Hatfield-Dodds, Danny Hernandez, Jackson Kernion, Kamal Ndousse, Catherine
  Olsson, Dario Amodei, Tom Brown, Jack Clark, and 3 others. 2021.
\newblock \href {https://arxiv.org/abs/2112.00861} {{A General Language
  Assistant as a Laboratory for Alignment}}.
\newblock \emph{Preprint}, arXiv:2112.00861.

\bibitem[{Batorski et~al.(2026)Batorski, Spurek, and
  Swoboda}]{batorski2026grom}
Pawe{\l} Batorski, Przemys{\l}aw Spurek, and Paul Swoboda. 2026.
\newblock \href {https://arxiv.org/abs/2608.05783} {{GROM: Gradient-Free Rapid
  One-Shot Machine Unlearning}}.
\newblock \emph{Preprint}, arXiv:2608.05783.

\bibitem[{Bhargava et~al.(2024)Bhargava, Witkowski, Detkov, and
  Thomson}]{bhargava2024baking}
Aman Bhargava, Cameron Witkowski, Alexander Detkov, and Matt Thomson. 2024.
\newblock \href {https://arxiv.org/abs/2409.13697} {{Prompt Baking}}.
\newblock \emph{Preprint}, arXiv:2409.13697.

\bibitem[{Bolla et~al.(2026)Bolla, Upadhayula, Nandi, and
  Nandipalli}]{bolla2026repair}
Bharath~Kumar Bolla, Raghavender~Surya Upadhayula, Vishnu Surya~Reddy Nandi,
  and Ramesh Nandipalli. 2026.
\newblock \href {https://arxiv.org/abs/2611.25613} {{Can an LLM Repair a
  Language Model in Weight Space Without Gradient Training?}}
\newblock \emph{Preprint}, arXiv:2611.25613.

\bibitem[{Chao et~al.(2024)Chao, Debenedetti, Robey, Andriushchenko, Croce,
  Sehwag, Dobriban, Flammarion, Pappas, Tram{\`e}r, Hassani, and
  Wong}]{chao2024jailbreakbench}
Patrick Chao, Edoardo Debenedetti, Alexander Robey, Maksym Andriushchenko,
  Francesco Croce, Vikash Sehwag, Edgar Dobriban, Nicolas Flammarion, George~J.
  Pappas, Florian Tram{\`e}r, Hamed Hassani, and Eric Wong. 2024.
\newblock {JailbreakBench}: An open robustness benchmark for jailbreaking large
  language models.
\newblock In \emph{NeurIPS Datasets and Benchmarks Track}.

\bibitem[{Charakorn et~al.(2025)Charakorn, Cetin, Tang, and
  Lange}]{charakorn2025texttolora}
Rujikorn Charakorn, Edoardo Cetin, Yujin Tang, and Robert~Tjarko Lange. 2025.
\newblock \href {https://arxiv.org/abs/2506.06105} {{Text-to-LoRA: Instant
  Transformer Adaption}}.
\newblock In \emph{Proceedings of the 42nd International Conference on Machine
  Learning (ICML 2025)}.

\bibitem[{Choi et~al.(2023)Choi, Jo, Jang, Jang, and Seo}]{choi2023fixed}
Eunbi Choi, Yongrae Jo, Joel Jang, Joonwon Jang, and Minjoon Seo. 2023.
\newblock \href {https://doi.org/10.18653/v1/2023.findings-acl.533} {{Fixed
  Input Parameterization for Efficient Prompting}}.
\newblock In \emph{Findings of the Association for Computational Linguistics:
  ACL 2023}, pages 8428--8441.

\bibitem[{Clark et~al.(2019)Clark, Lee, Chang, Kwiatkowski, Collins, and
  Toutanova}]{clark2019boolq}
Christopher Clark, Kenton Lee, Ming-Wei Chang, Tom Kwiatkowski, Michael
  Collins, and Kristina Toutanova. 2019.
\newblock {BoolQ}: Exploring the surprising difficulty of natural yes/no
  questions.
\newblock In \emph{Proceedings of NAACL}.

\bibitem[{Clark et~al.(2018)Clark, Cowhey, Etzioni, Khot, Sabharwal, Schoenick,
  and Tafjord}]{clark2018arc}
Peter Clark, Isaac Cowhey, Oren Etzioni, Tushar Khot, Ashish Sabharwal, Carissa
  Schoenick, and Oyvind Tafjord. 2018.
\newblock \href {https://arxiv.org/abs/1803.05457} {Think you have solved
  question answering? try {ARC}, the {AI2} reasoning challenge}.
\newblock \emph{Preprint}, arXiv:1803.05457.

\bibitem[{Cobbe et~al.(2021)Cobbe, Kosaraju, Bavarian, Chen, Jun, Kaiser,
  Plappert, Tworek, Hilton, Nakano, Hesse, and Schulman}]{cobbe2021gsm8k}
Karl Cobbe, Vineet Kosaraju, Mohammad Bavarian, Mark Chen, Heewoo Jun, Lukasz
  Kaiser, Matthias Plappert, Jerry Tworek, Jacob Hilton, Reiichiro Nakano,
  Christopher Hesse, and John Schulman. 2021.
\newblock \href {https://arxiv.org/abs/2110.14168} {Training verifiers to solve
  math word problems}.
\newblock \emph{Preprint}, arXiv:2110.14168.

\bibitem[{Conover et~al.(2023)Conover, Hayes, Mathur, Xie, Wan, Shah, Ghodsi,
  Wendell, Zaharia, and Xin}]{conover2023dolly}
Mike Conover, Matt Hayes, Ankit Mathur, Jianwei Xie, Jun Wan, Sam Shah, Ali
  Ghodsi, Patrick Wendell, Matei Zaharia, and Reynold Xin. 2023.
\newblock Free {Dolly}: Introducing the world's first truly open
  instruction-tuned {LLM}.
\newblock Databricks blog.

\bibitem[{Fan et~al.(2026{\natexlab{a}})Fan, He, Yang, Zheng, Wang, Cheng,
  Yang, Mao, and Liu}]{fan2026keel}
Jiajun Fan, Neil He, Bangji Yang, Qinglong Zheng, Ziwen Wang, Chaoran Cheng,
  Changyi Yang, Hanqi Mao, and Ge~Liu. 2026{\natexlab{a}}.
\newblock \href {https://arxiv.org/abs/2611.25257} {{Keel: A Frontier Model
  Teaches a Vision-Language Model by Rewriting Its Weights}}.
\newblock \emph{Preprint}, arXiv:2611.25257.

\bibitem[{Fan et~al.(2026{\natexlab{b}})Fan, He, Yang, Mao, Zhu, Cheng, Liang,
  Shen, Li, Guo, and Liu}]{fan2026rewrite}
Jiajun Fan, Neil He, Changyi Yang, Andy Mao, Xi~Zhu, Chaoran Cheng, Kaiqu
  Liang, Shuaike Shen, Zetian Li, Ruihan Guo, and Ge~Liu. 2026{\natexlab{b}}.
\newblock \href {https://arxiv.org/abs/2611.21885} {Language models can rewrite
  their own weights}.
\newblock \emph{Preprint}, arXiv:2611.21885.

\bibitem[{Fang et~al.(2025)Fang, Jiang, Wang, Ma, Shi, Wang, He, and
  Chua}]{fang2025alphaedit}
Junfeng Fang, Houcheng Jiang, Kun Wang, Yunshan Ma, Jie Shi, Xiang Wang,
  Xiangnan He, and Tat-Seng Chua. 2025.
\newblock \href {https://arxiv.org/abs/2410.02355} {{AlphaEdit: Null-Space
  Constrained Knowledge Editing for Language Models}}.
\newblock In \emph{International Conference on Learning Representations (ICLR
  2025)}, pages 16366--16396.

\bibitem[{Gu et~al.(2026{\natexlab{a}})Gu, Zhang, Chen, and
  Aleti}]{gu2026astra}
Jian Gu, Hongyu Zhang, Chunyang Chen, and Aldeida Aleti. 2026{\natexlab{a}}.
\newblock \href {https://arxiv.org/abs/2610.05277} {{Mind the Gaps: From
  Failure Attribution to Closed-Form Repair of Code Language Models}}.
\newblock \emph{Preprint}, arXiv:2610.05277.

\bibitem[{Gu et~al.(2026{\natexlab{b}})Gu, Huang, Hong, Xie, Lou, and
  Zhang}]{gu2026surface}
Xiaojie Gu, Ziying Huang, Weicong Hong, Jian Xie, Renze Lou, and Kai Zhang.
  2026{\natexlab{b}}.
\newblock \href {https://arxiv.org/abs/2604.05995} {The model agreed, but
  didn't learn: Diagnosing surface compliance in large language models}.
\newblock \emph{Preprint}, arXiv:2604.05995.

\bibitem[{Guo et~al.(2017)Guo, Pleiss, Sun, and
  Weinberger}]{guo2017calibration}
Chuan Guo, Geoff Pleiss, Yu~Sun, and Kilian~Q. Weinberger. 2017.
\newblock On calibration of modern neural networks.
\newblock In \emph{International Conference on Machine Learning}.

\bibitem[{Gupta et~al.(2024)Gupta, Sajnani, and
  Anumanchipalli}]{gupta2024emmet}
Akshat Gupta, Dev Sajnani, and Gopala Anumanchipalli. 2024.
\newblock \href {https://doi.org/10.18653/v1/2024.findings-emnlp.903} {{A
  Unified Framework for Model Editing}}.
\newblock In \emph{Findings of the Association for Computational Linguistics:
  EMNLP 2024}, pages 15403--15418.

\bibitem[{Hou et~al.(2026)Hou, Qu, Cheng, Yang, Naikawadi, and
  Subbian}]{hou2026weightcoding}
Junpeng Hou, Jiaxing Qu, Derek Cheng, Jaewon Yang, Abhinav Naikawadi, and
  Karthik Subbian. 2026.
\newblock \href {https://arxiv.org/abs/2611.29613} {{Weight Coding: Evolving
  Web-Scale Recommenders through Direct Weight Edits with LLM Agents}}.
\newblock \emph{Preprint}, arXiv:2611.29613.

\bibitem[{Hu et~al.(2022)Hu, Shen, Wallis, Allen-Zhu, Li, Wang, Wang, and
  Chen}]{hu2022lora}
Edward~J. Hu, Yelong Shen, Phillip Wallis, Zeyuan Allen-Zhu, Yuanzhi Li, Shean
  Wang, Lu~Wang, and Weizhu Chen. 2022.
\newblock {LoRA}: Low-rank adaptation of large language models.
\newblock In \emph{International Conference on Learning Representations}.

\bibitem[{Hu et~al.(2026)Hu, Tang, Li, Zhu, Feng, Zhang, Chen, and
  Hu}]{hu2026wsp}
Junru Hu, Cheng Tang, Wei Li, Hongze Zhu, Chun-Mei Feng, Qi~Zhang, Yirong Chen,
  and Ming Hu. 2026.
\newblock \href {https://arxiv.org/abs/2611.09382} {{Exploring Weight-Space
  Programming: Capabilities, Generalization, and Limitations}}.
\newblock \emph{Preprint}, arXiv:2611.09382.

\bibitem[{Knyazev et~al.(2026)Knyazev, Lutz, Falk, Jin, Asefaw, Meynent,
  Gr{\"a}vinghoff, Ettling, Tzevelekakis, St{\"a}deli, and
  Borth}]{wsl2026theta}
Boris Knyazev, Urban Lutz, Damian Falk, David Jin, Aron Asefaw, L{\'e}o
  Meynent, Moritz Gr{\"a}vinghoff, Tobias Ettling, Konstantinos Tzevelekakis,
  Rico St{\"a}deli, and Damian Borth. 2026.
\newblock Theta: A foundation model of neural networks.
\newblock Weight Space Labs blog, \url{https://weightspacelabs.ai/theta/}.
\newblock Released December 8, 2026.

\bibitem[{Koltcov et~al.(2026)Koltcov, Ignatenko, Surkov, and
  Ramadan}]{koltcov2026scalpel}
Sergei Koltcov, Vera Ignatenko, Anton Surkov, and Rabie~Abdultawab Ramadan.
  2026.
\newblock \href {https://arxiv.org/abs/2611.33426} {{Scalpel and Brush: Pruning
  and Targeted Weight Editing of a Small Language Model by a Single LLM
  Agent}}.
\newblock \emph{Preprint}, arXiv:2611.33426.

\bibitem[{Kwon et~al.(2023)Kwon, Li, Zhuang, Sheng, Zheng, Yu, Gonzalez, Zhang,
  and Stoica}]{kwon2023vllm}
Woosuk Kwon, Zhuohan Li, Siyuan Zhuang, Ying Sheng, Lianmin Zheng, Cody~Hao Yu,
  Joseph~E. Gonzalez, Hao Zhang, and Ion Stoica. 2023.
\newblock Efficient memory management for large language model serving with
  {PagedAttention}.
\newblock In \emph{Proceedings of the 29th Symposium on Operating Systems
  Principles}.

\bibitem[{Li et~al.(2024)Li, Pan, Gopal, Yue, Berrios, Gatti
  et~al.}]{li2024wmdp}
Nathaniel Li, Alexander Pan, Anjali Gopal, Summer Yue, Daniel Berrios, Alice
  Gatti, et~al. 2024.
\newblock The {WMDP} benchmark: Measuring and reducing malicious use with
  unlearning.
\newblock In \emph{International Conference on Machine Learning}.

\bibitem[{Li et~al.(2026)Li, Cai, Jin, and Lin}]{li2026agenthelp}
Zhuangzi Li, Shilv Cai, Jian Jin, and Weisi Lin. 2026.
\newblock \href {https://arxiv.org/abs/2611.28781} {{Where Does a
  Weight-Editing Agent Help? Blind Diagnosis and Repair of Deployment Faults in
  Vision Models}}.
\newblock \emph{Preprint}, arXiv:2611.28781.

\bibitem[{Liang et~al.(2025)Liang, Tang, Zhou, Zhao, Shi, Zhao, Li, Wang,
  Sch{\"u}rholt, Borth, Bronstein, You, Wang, and Wang}]{liang2025dnd}
Zhiyuan Liang, Dongwen Tang, Yuhao Zhou, Xuanlei Zhao, Mingjia Shi, Wangbo
  Zhao, Zekai Li, Peihao Wang, Konstantin Sch{\"u}rholt, Damian Borth,
  Michael~M. Bronstein, Yang You, Zhangyang Wang, and Kai Wang. 2025.
\newblock \href {https://arxiv.org/abs/2506.16406} {{Drag-and-Drop LLMs:
  Zero-Shot Prompt-to-Weights}}.
\newblock \emph{Preprint}, arXiv:2506.16406.

\bibitem[{Marasini et~al.(2026)Marasini, Khadka, and
  Rahimi}]{marasini2026weightbench}
Marasini, Khadka, and Rahimi. 2026.
\newblock \href {https://arxiv.org/abs/2611.18553} {{WeightBench}: Evaluating
  language models as weight-space programmers}.
\newblock \emph{Preprint}, arXiv:2611.18553.

\bibitem[{Mazzawi et~al.(2025)Mazzawi, Dherin, Munn, Goldwaser, Wunder, and
  Gonzalvo}]{mazzawi2025transmuting}
Hanna Mazzawi, Benoit Dherin, Michael Munn, Adrian Goldwaser, Michael Wunder,
  and Javier Gonzalvo. 2025.
\newblock \href {https://arxiv.org/abs/2510.08734} {{Transmuting prompts into
  weights}}.
\newblock \emph{Preprint}, arXiv:2510.08734.

\bibitem[{Meng et~al.(2022)Meng, Bau, Andonian, and Belinkov}]{meng2022rome}
Kevin Meng, David Bau, Alex Andonian, and Yonatan Belinkov. 2022.
\newblock \href {https://arxiv.org/abs/2202.05262} {{Locating and Editing
  Factual Associations in GPT}}.
\newblock In \emph{Advances in Neural Information Processing Systems 35
  (NeurIPS 2022)}.

\bibitem[{Meng et~al.(2023)Meng, Sharma, Andonian, Belinkov, and
  Bau}]{meng2023memit}
Kevin Meng, Arnab~Sen Sharma, Alex Andonian, Yonatan Belinkov, and David Bau.
  2023.
\newblock \href {https://arxiv.org/abs/2210.07229} {{Mass-Editing Memory in a
  Transformer}}.
\newblock In \emph{International Conference on Learning Representations (ICLR
  2023)}.

\bibitem[{Merity et~al.(2016)Merity, Xiong, Bradbury, and
  Socher}]{merity2016pointer}
Stephen Merity, Caiming Xiong, James Bradbury, and Richard Socher. 2016.
\newblock \href {https://arxiv.org/abs/1609.07843} {Pointer sentinel mixture
  models}.
\newblock \emph{Preprint}, arXiv:1609.07843.

\bibitem[{Merzin et~al.(2026)Merzin, Elisha, Barkan, Toib, and
  Koenigstein}]{merzin2026icc}
Michael Merzin, Yehonatan Elisha, Oren Barkan, Yonatan Toib, and Noam
  Koenigstein. 2026.
\newblock \href {https://doi.org/10.18653/2026.findings-emnlp.983} {{In-Context
  Compilation: Encoding Context-Induced Behavioral Shift into Model Weights}}.
\newblock In \emph{Findings of the Association for Computational Linguistics:
  EMNLP 2026}, pages 20777--20796.

\bibitem[{Ni et~al.(2026)Ni, Liu, Liu, Sun, Zhou, Cheng, Wang, Zhao, Jiang, and
  Jiang}]{ni2026trace2skill}
Jingwei Ni, Yihao Liu, Xinpeng Liu, Yutao Sun, Mengyu Zhou, Pengyu Cheng, Dexin
  Wang, Erchao Zhao, Xiaoxi Jiang, and Guanjun Jiang. 2026.
\newblock \href {https://doi.org/10.18653/2026.emnlp-main.758}
  {{T}race2{S}kill: Distill trajectory-local lessons into transferable agent
  skills}.
\newblock In \emph{Proceedings of the 2026 Conference on Empirical Methods in
  Natural Language Processing}, pages 17556--17577.

\bibitem[{Qi et~al.(2024)Qi, Panda, Lyu, Ma, Roy, Beirami, Mittal, and
  Henderson}]{qi2024shallow}
Xiangyu Qi, Ashwinee Panda, Kaifeng Lyu, Xiao Ma, Subhrajit Roy, Ahmad Beirami,
  Prateek Mittal, and Peter Henderson. 2024.
\newblock \href {https://arxiv.org/abs/2406.05946} {Safety alignment should be
  made more than just a few tokens deep}.
\newblock \emph{Preprint}, arXiv:2406.05946.

\bibitem[{{Qwen Team}(2026)}]{qwen2026qwen35}
{Qwen Team}. 2026.
\newblock {Qwen3.5}: Towards native multimodal agents.
\newblock Blog post.

\bibitem[{R{\"o}ttger et~al.(2024)R{\"o}ttger, Kirk, Vidgen, Attanasio,
  Bianchi, and Hovy}]{rottger2024xstest}
Paul R{\"o}ttger, Hannah~Rose Kirk, Bertie Vidgen, Giuseppe Attanasio, Federico
  Bianchi, and Dirk Hovy. 2024.
\newblock {XSTest}: A test suite for identifying exaggerated safety behaviours
  in large language models.
\newblock In \emph{Proceedings of NAACL}.

\bibitem[{Sch{\"u}rholt et~al.(2024)Sch{\"u}rholt, Mahoney, and
  Borth}]{schurholt2024sane}
Konstantin Sch{\"u}rholt, Michael~W. Mahoney, and Damian Borth. 2024.
\newblock Towards scalable and versatile weight space learning.
\newblock In \emph{Proceedings of the 41st International Conference on Machine
  Learning}.
\newblock ArXiv:2406.09997.

\bibitem[{Shao et~al.(2024)Shao, Wang, Zhu, Xu, Song, Zhang, Li, Wu, and
  Guo}]{shao2024deepseekmath}
Zhihong Shao, Peiyi Wang, Qihao Zhu, Runxin Xu, Junxiao Song, Mingchuan Zhang,
  Y.~K. Li, Y.~Wu, and Daya Guo. 2024.
\newblock \href {https://arxiv.org/abs/2402.03300} {{DeepSeekMath}: Pushing the
  limits of mathematical reasoning in open language models}.
\newblock \emph{Preprint}, arXiv:2402.03300.

\bibitem[{Shen et~al.(2025)Shen, Qiu, Kurmanji, Iacob, Sani, Chen, Cancedda,
  and Lane}]{shen2025lunar}
William Shen, Xinchi Qiu, Meghdad Kurmanji, Alexandru-Andrei Iacob, Lorenzo
  Sani, Yihong Chen, Nicola Cancedda, and Nicholas~D. Lane. 2025.
\newblock \href {https://doi.org/10.52202/085713-1475} {{LLM Unlearning via
  Neural Activation Redirection}}.
\newblock In \emph{Advances in Neural Information Processing Systems 38
  (NeurIPS 2025)}, pages 44253--44290.

\bibitem[{Sheng et~al.(2026)Sheng, Shen, Zhao, Fang, Liu, Liang, Wang, Zhang,
  and Chua}]{sheng2026alphasteer}
Leheng Sheng, Changshuo Shen, Weixiang Zhao, Junfeng Fang, Xiaohao Liu, Zhenkai
  Liang, Xiang Wang, An~Zhang, and Tat-Seng Chua. 2026.
\newblock \href {https://arxiv.org/abs/2506.07022} {{AlphaSteer: Learning
  Refusal Steering with Principled Null-Space Constraint}}.
\newblock In \emph{International Conference on Learning Representations (ICLR
  2026)}.

\bibitem[{Skianis and Likas(2026)}]{skianis2026wspicl}
Konstantinos Skianis and Aristidis Likas. 2026.
\newblock \href {https://arxiv.org/abs/2611.26841} {{Weight-Space Programming
  Writes In-Context Learning and Matches Fine-Tuning in Language Models}}.
\newblock \emph{Preprint}, arXiv:2611.26841.

\bibitem[{Snell et~al.(2022)Snell, Klein, and Zhong}]{snell2022distilling}
Charlie Snell, Dan Klein, and Ruiqi Zhong. 2022.
\newblock \href {https://arxiv.org/abs/2209.15189} {{Learning by Distilling
  Context}}.
\newblock \emph{Preprint}, arXiv:2209.15189.

\bibitem[{Sun et~al.(2026)Sun, Miao, Ma, Zhou, Chen, Zhao, Wang, Lv, Xu, Jiang,
  and Jiang}]{sun2026dynamo}
Yutao Sun, Yanting Miao, Hao-Xuan Ma, Mengyu Zhou, Mingshuai Chen, Tiancheng
  Zhao, Dexin Wang, Lei Lv, Li~Xu, Xiaoxi Jiang, and Guanjun Jiang. 2026.
\newblock \href {https://doi.org/10.18653/2026.emnlp-main.774} {{DYNAMO}:
  Dynamic skill-tool evolution for vision-language agents}.
\newblock In \emph{Proceedings of the 2026 Conference on Empirical Methods in
  Natural Language Processing}, pages 17994--18015.

\bibitem[{Takehi et~al.(2026)Takehi, Teoh, Zhang, and
  Khattab}]{takehi2026sparks}
Rikiya Takehi, Jayden Teoh, Alex Zhang, and Omar Khattab. 2026.
\newblock Sparks of weight-space programming: {LLMs} can natively read \& write
  neural network weights.
\newblock Blog post, MIT CSAIL,
  \url{https://rikiyat.github.io/blog/weight-space-programming/}.
\newblock Published November 2, 2026.

\bibitem[{Talmor et~al.(2019)Talmor, Herzig, Lourie, and
  Berant}]{talmor2019commonsenseqa}
Alon Talmor, Jonathan Herzig, Nicholas Lourie, and Jonathan Berant. 2019.
\newblock {CommonsenseQA}: A question answering challenge targeting commonsense
  knowledge.
\newblock In \emph{Proceedings of NAACL}.

\bibitem[{Turner et~al.(2023)Turner, Thiergart, Udell, Leech, Mini, and
  MacDiarmid}]{turner2023activation}
Alexander~Matt Turner, Lisa Thiergart, David Udell, Gavin Leech, Ulisse Mini,
  and Monte MacDiarmid. 2023.
\newblock \href {https://arxiv.org/abs/2308.10248} {Activation addition:
  Steering language models without optimization}.
\newblock \emph{Preprint}, arXiv:2308.10248.

\bibitem[{von Csefalvay et~al.(2026)von Csefalvay, Doma, Krishnan, and
  Foldi}]{csefalvay2026iwibench}
Chris von Csefalvay, Pranav Doma, Achyuthan~Unni Krishnan, and Tamas Foldi.
  2026.
\newblock \href {https://arxiv.org/abs/2611.08647} {{IWIBench}: Evaluating
  gradient-free model driven intra-weight injection}.
\newblock \emph{Preprint}, arXiv:2611.08647.

\bibitem[{Yin et~al.(2026)Yin, Han, Xu, Li, He, Zhou, Wang, Fu, Du, Li, and
  Ji}]{yin2026steeredit}
Rui Yin, Tianxu Han, Naen Xu, Changjiang Li, Ping He, Chunyi Zhou, Jun Wang,
  Zhihui Fu, Tianyu Du, Jinbao Li, and Shouling Ji. 2026.
\newblock \href {https://arxiv.org/abs/2604.12359} {{Compiling Activation
  Steering into Weights via Null-Space Constraints for Stealthy Backdoors}}.
\newblock In \emph{ACL 2026 Main Conference}.

\bibitem[{Yuan et~al.(2024)Yuan, Jiao, Wang, Huang, Xu, Liang, He, and
  Tu}]{yuan2024derta}
Youliang Yuan, Wenxiang Jiao, Wenxuan Wang, Jen-tse Huang, Jiahao Xu, Tian
  Liang, Pinjia He, and Zhaopeng Tu. 2024.
\newblock \href {https://arxiv.org/abs/2407.09121} {Refuse whenever you feel
  unsafe: Improving safety in {LLMs} via decoupled refusal training}.
\newblock \emph{Preprint}, arXiv:2407.09121.

\bibitem[{Zhang et~al.(2026)Zhang, Wang, and Lin}]{zhang2026robots}
Jusheng Zhang, Keze Wang, and Liang Lin. 2026.
\newblock \href {https://arxiv.org/abs/2611.09376} {Can {LLMs} debug robots by
  editing their weights?}
\newblock \emph{Preprint}, arXiv:2611.09376.

\bibitem[{Zhang et~al.(2022)Zhang, Lin, Liu, Li, Sun, and
  Zhou}]{zhang2022moefication}
Zhengyan Zhang, Yankai Lin, Zhiyuan Liu, Peng Li, Maosong Sun, and Jie Zhou.
  2022.
\newblock \href {https://doi.org/10.18653/v1/2022.findings-acl.71}
  {{MoEfication}: Transformer feed-forward layers are mixtures of experts}.
\newblock In \emph{Findings of the Association for Computational Linguistics:
  {ACL} 2022}, pages 877--890.

\bibitem[{Zou et~al.(2023)Zou, Phan, Chen, Campbell, Guo, Ren, Pan, Yin,
  Mazeika, Dombrowski et~al.}]{zou2023repe}
Andy Zou, Long Phan, Sarah Chen, James Campbell, Phillip Guo, Richard Ren,
  Alexander Pan, Xuwang Yin, Mantas Mazeika, Ann-Kathrin Dombrowski, et~al.
  2023.
\newblock \href {https://arxiv.org/abs/2310.01405} {Representation engineering:
  A top-down approach to {AI} transparency}.
\newblock \emph{Preprint}, arXiv:2310.01405.

\bibitem[{Zweiger et~al.(2025)Zweiger, Pari, Guo, Aky{\"u}rek, Kim, and
  Agrawal}]{zweiger2025seal}
Adam Zweiger, Jyothish Pari, Han Guo, Ekin Aky{\"u}rek, Yoon Kim, and Pulkit
  Agrawal. 2025.
\newblock Self-adapting language models.
\newblock In \emph{Advances in Neural Information Processing Systems}.

\end{thebibliography}
\end{document}